\documentclass[10pt, a4paper, twocolumn, copyright, gdm]{google}
\usepackage[numbers, sort&compress]{natbib}
\usepackage{tikz}
\usetikzlibrary{arrows.meta, calc}
\usepackage{fontawesome5} %
\usepackage{pifont}
\usepackage{array}
\usepackage{tabularx}
\usepackage{colortbl}
\usepackage{multirow}
\definecolor{indomainbg}{HTML}{DCE6F1}
\definecolor{outdomainbg}{HTML}{F6E3D5}

\definecolor{baselinebg}{HTML}{F5F5F5} %
\definecolor{oursbg}{HTML}{F4F9F1} %
\definecolor{gaingreen}{HTML}{2E8B57}
\newcommand{\gain}[1]{\,{\scriptsize\color{gaingreen}$\uparrow$#1}}

\AtBeginDocument{\crefname{appendix}{Sec.}{Secs.}\Crefname{appendix}{Section}{Sections}}

\usepackage{xspace}
\makeatletter
\DeclareRobustCommand\onedot{\futurelet\@let@token\@onedot}
\def\@onedot{\ifx\@let@token.\else.\null\fi\xspace}

\makeatother

\usepackage[capitalize]{cleveref}
\crefname{section}{Sec.}{Secs.}
\Crefname{section}{Section}{Sections}
\Crefname{table}{Table}{Tables}
\crefname{table}{Tab.}{Tabs.}

\usepackage{adjustbox}
\AddToHook{env/tikzpicture/before}{\begin{adjustbox}{max width=\linewidth}}
\AddToHook{env/tikzpicture/after}{\end{adjustbox}}

\newcommand{\figfontscale}{0.91}
\makeatletter
\let\figcompat@fontsize\fontsize
\newcommand{\figcompat@figfonts}{%
  \renewcommand{\fontsize}[2]{%
    \ifdim ##1pt<13pt
      \figcompat@fontsize{\fpeval{\figfontscale*(##1)}}{\fpeval{\figfontscale*(##2)}}%
    \else
      \figcompat@fontsize{##1}{##2}%
    \fi}%
  \renewcommand{\tiny}{\fontsize{5}{6}\selectfont}%
  \renewcommand{\scriptsize}{\fontsize{7}{8}\selectfont}%
  \renewcommand{\footnotesize}{\fontsize{8}{9.5}\selectfont}%
  \renewcommand{\small}{\fontsize{9}{11}\selectfont}%
  \renewcommand{\normalsize}{\fontsize{10}{12}\selectfont}%
  \renewcommand{\large}{\fontsize{12}{14}\selectfont}%
  \normalsize}
\tikzset{every picture/.append style={execute at begin picture={\figcompat@figfonts}}}
\makeatother

\newlength{\colfigwidth}   
\newlength{\coltabwidth}   
\makeatletter
\newlength{\figcompat@colwidth}
\AddToHook{env/figure/begin}{\setlength{\figcompat@colwidth}{\colfigwidth}}
\AddToHook{env/table/begin}{\setlength{\figcompat@colwidth}{\coltabwidth}}
\g@addto@macro\@floatboxreset{%
  \ifdim\figcompat@colwidth>\z@\if@twocolumn\else\setlength{\linewidth}{\figcompat@colwidth}\fi\fi}
\AtBeginCaption{\linewidth\hsize}
\makeatother

\titleformat{\section}{\large\bfseries\headingfont\raggedright}{\thesection.}{0.5em}{#1}[]
\titleformat{\subsection}{\bfseries\raggedright}{\thesubsection.}{0.5em}{#1}[]
\titleformat{\subsubsection}{\bfseries\itshape\raggedright}{\thesubsubsection.}{0.5em}{#1}[]

\titlespacing*{\paragraph}{0pt}{1.5ex plus 0.5ex minus 0.2ex}{1em}

\makeatletter
\if@twocolumn\fi
\makeatother

\uselogo{}

\newcommand{\titlebreak}{\\}
\title{Knowing How Far Is Not Knowing Which Way:\titlebreak Robotics Progress Ranking Model for Test-Time Steering}

\author[1,$\dagger$]{Wenqi~Wang}
\author[2]{Runze~Li}
\author[3]{Sergio~Arnaud}
\author[1,4]{Yuwen~Tan}
\author[2]{Yunhan~Zhao}
\author[4]{Yilin~Wang}
\author[3]{Franziska~Meier}
\author[2]{Yuchi~Liu}
\author[1]{Kate~Saenko}
\author[1,2]{Boqing~Gong}

\affil[1]{Boston University}
\affil[2]{Google DeepMind}
\affil[3]{Waymo}
\affil[4]{Google}
\affil[$\dagger$]{Work done as a student researcher at Google DeepMind}

\begin{abstract}

Despite strong manipulation performance, generative robot policies remain vulnerable at test time to subtle sampling deviations that compound into task failure. Test-time steering mitigates these errors without retraining by rolling out candidate actions in a simulator or world model and scoring predicted futures with a progress model. However, we identify a fundamental granularity mismatch: most existing progress models estimate global trajectory advancement, yet struggle to discriminate among local candidate rollouts branching from a shared history. To bridge this gap, we introduce Robotics Progress Ranking Model (RoboPRM), an architecture-agnostic framework unifying global progress estimation with fine-grained local candidate ranking. The key to RoboPRM is to align training with test-time behavior; we therefore branch from intermediate demonstration states and perturb actions across multiple scales to synthesize counterfactual rollouts labeled by simulator subgoal outcomes. We validate RoboPRM on both a vision-language model and a lightweight video-latent Q-Former. RoboPRM improves local ranking accuracy over the best existing progress model by 15.7 points on LIBERO and, as a plug-and-play scorer, raises closed-loop success rates of diverse policies across LIBERO, LIBERO-Plus, and RoboTwin~2.0 by up to 7.2 points.

\end{abstract}

\begin{document}

\maketitle
\renewcommand{\titlebreak}{ }
\makeatletter\if@twocolumn\else\suppressfloats[t]\fi\makeatother

\section{Introduction}
\label{sec:intro}

\begin{figure}[t]
  \centering
  \definecolor{dcink}{HTML}{343A40}
  \definecolor{dcmuted}{HTML}{6C757D}
  \definecolor{dcfail}{HTML}{B5615A}
  \definecolor{candc}{HTML}{2B7DE9} %
  \definecolor{progc}{HTML}{BF8420} %
  \definecolor{rankc}{HTML}{2F5FBF} %
  \def\aw{0.3mm} \def\ahw{0.85mm} \def\ahl{1.5mm}
  \def\act#1#2#3{\path[#1] let \p1 = ($(#3)-(#2)$), \n1 = {veclen(\x1,\y1)}, \n2 = {atan2(\y1,\x1)} in
    [shift={(#2)}, rotate=\n2]
    (0pt, -\aw) -- (\n1-\ahl, -\aw) -- (\n1-\ahl, -\ahw) -- (\n1, 0pt) -- (\n1-\ahl, \ahw) -- (\n1-\ahl, \aw) -- (0pt, \aw) -- cycle;}
  \def\frm#1#2#3#4#5{%
    \begin{scope}
      \clip[rounded corners=1.5pt] (#1, #2) rectangle ++(#3, #4);
      \node[inner sep=0pt, anchor=south west] at (#1, #2) {\includegraphics[width=#3cm, height=#4cm]{figs/1_intro/granularity/#5}};
    \end{scope}
    \draw[dcmuted!60, line width=0.3pt, rounded corners=1.5pt] (#1, #2) rectangle ++(#3, #4);}
  \begin{tikzpicture}[x=1cm, y=1cm, font=\footnotesize, text=dcink,
      dot/.style={circle, draw=dcink, fill=white, line width=0.7pt, inner sep=0pt, minimum size=4.2pt},
      ndot/.style={dot, draw=dcfail},
      fork/.style={dot, fill=dcink, minimum size=5pt},
      seg/.style={-{Stealth[length=1.5mm, width=1.2mm]}, line width=0.8pt, draw=dcink},
      neg/.style={seg, draw=dcfail, dash pattern=on 2.2pt off 1.5pt},
      ttl/.style={anchor=west, font=\small},
      note/.style={font=\footnotesize, text=dcmuted},
      ok/.pic={\fill[gaingreen] (0,0) circle (0.115);
        \draw[white, line width=0.7pt, line cap=round, line join=round] (-0.055,0.0) -- (-0.015,-0.045) -- (0.06,0.05);},
      bad/.pic={\fill[dcfail] (0,0) circle (0.115);
        \draw[white, line width=0.7pt, line cap=round] (-0.045,-0.045) -- (0.045,0.045) (-0.045,0.045) -- (0.045,-0.045);},
      pics/bar/.style n args={3}{code={
        \fill[#3!24, rounded corners=0.9pt] (0,-0.065) rectangle (#2,0.065);
        \fill[#3, rounded corners=0.9pt] (0,-0.065) rectangle ({(#2)*#1},0.065);}},
      link/.style={draw=dcmuted, line width=0.7pt, dash pattern=on 1.4pt off 1.2pt},
      net/.style={draw=#1!80, fill=#1!10, rounded corners=2pt, line width=0.6pt, align=center, inner sep=2pt},
      flow/.style={-{Stealth[length=1.1mm, width=0.9mm]}, line width=0.5pt, draw=dcmuted},
      tag/.style={font=\scriptsize, fill=white, fill opacity=0.85, text opacity=1, rounded corners=1pt,
        inner sep=1.3pt},
      cand/.style={font=\scriptsize, text=white, fill=candc, rounded corners=1.2pt, inner sep=1.2pt,
        text height=1.25ex, text depth=0.15ex},
      roll/.style={draw=white, fill=candc, line width=0.45pt, line join=round},
      candlo/.style={cand, text=candc, fill=candc!16!white, draw=candc!55, line width=0.3pt},
      rolllo/.style={draw=candc!75, fill=candc!28!white, line width=0.3pt, line join=round}]
    \def\pw{8.2} %
    \def\fw{1.9} \def\fh{1.267} %
    \begin{scope}[shift={(0, 2.95)}]
      \node[ttl] at (-0.06, 3.57) {\textbf{(a) Global progress: \textit{how far}}};
      \node[note, anchor=east, inner sep=0pt] (la) at (\pw, 3.57) {progress score $P \approx t / T$};
      \pic at ([xshift=-0.6cm]la.west) {bar={0.6}{0.46}{progc}};
      \node[note, anchor=west, inner sep=0pt] at (0.06, 3.14) {robot trajectory};
      \foreach \i/\x/\y/\v in {1/0.95/2.74/0.10, 2/3.05/3.14/0.48, 3/5.15/2.74/0.72, 4/7.25/3.14/0.96} {
        \frm{\x-0.5*\fw}{1.08}{\fw}{\fh}{stage_\i.png}
        \draw[link] (\x, \y) -- (\x, 1.08+\fh);
        \draw[flow] (\x, 1.05) -- (\x, 0.88);
        \draw[flow] (\x, 0.38) -- (\x, 0.19);
        \pic at (\x-0.5*\fw, 0.07) {bar={\v}{\fw}{progc}};
      }
      \node[net=progc, minimum width=\pw cm, minimum height=0.44cm] at (0.5*\pw, 0.63) {Progress Model};
      \node[dot] (a1) at (0.95, 2.74) {};
      \node[dot] (a2) at (3.05, 3.14) {};
      \node[fork] (a3) at (5.15, 2.74) {};
      \node[dot] (a4) at (7.25, 3.14) {};
      \draw[seg] (a1) to[out=0, in=180] (a2);
      \draw[seg] (a2) to[out=0, in=180] (a3);
      \draw[seg] (a3) to[out=0, in=180] (a4);
      \node[font=\scriptsize] at (1.23, 2.55) {$o_1$};
      \node[font=\scriptsize] at (5.43, 2.55) {$o_t$};
      \node[font=\scriptsize] at (7.55, 2.95) {$o_T$};
    \end{scope}
    \def\gw{3.08} \def\gh{1.932} %
    \def\gx{5.12} %
    \begin{scope}[shift={(0, 0)}]
      \node[ttl] at (-0.06, 2.27) {\textbf{(b) Local ranking: \textit{which way}}};
      \node[note, anchor=east, inner sep=0pt] (lb) at (\pw, 2.27) {ranking score $R$};
      \pic at ([xshift=-0.6cm]lb.west) {bar={0.6}{0.46}{rankc}};
      \node[fork] (o) at (0.78, 1.066) {};
      \foreach \d in {0.10, 0.18, 0.26} {\fill[dcink] (0.36-0.989*\d, 1.004-0.146*\d) circle (0.5pt);}
      \draw[seg] (0.36, 1.004) -- (o);
      \node[font=\scriptsize] at (0.68, 0.78) {$o_t$};
      \foreach \k/\y/\sty/\lab/\mark/\v in {1/1.616/dot/cand/ok/0.88, 2/1.066/ndot/candlo/bad/0.36, 3/0.516/ndot/candlo/bad/0.22} {
        \node[\sty] (c\k) at (1.5, \y) {};
        \node[\lab] at (1.86, \y) {$\tau^\k$};
        \pic at (2.27, \y) {\mark};
        \draw[flow] (2.43, \y) -- (2.59, \y);
        \draw[flow] (3.79, \y) -- (3.95, \y);
        \pic at (3.99, \y) {bar={\v}{0.91}{rankc}};
      }
      \draw[seg] (o) to[bend left=12] (c1);
      \draw[neg] (o) -- (c2);
      \draw[neg] (o) to[bend right=12] (c3);
      \node[net=rankc, minimum width=1.16cm, minimum height=1.56cm] at (3.19, 1.066) {Ranking\\Model};
      \node[note, anchor=base, inner sep=0pt] at (1.42, 0) {candidate rollouts};
      \frm{\gx}{0}{\gw}{\gh}{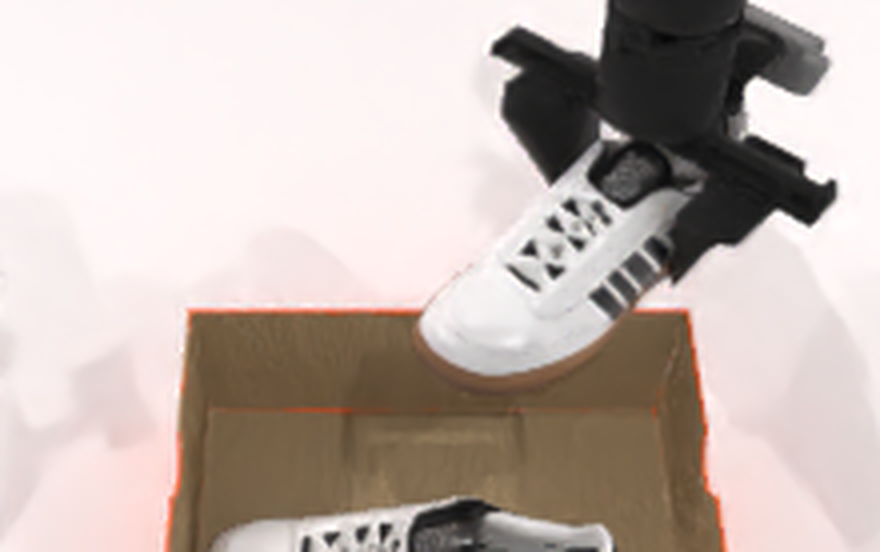}
      \node[tag, anchor=north west] at (\gx+0.07, \gh-0.07) {$o_t$};
      \begin{scope}[shift={(\gx, \gh)}, x=\gw cm/220, y=-\gw cm/220]
        \coordinate (s) at (106, 86); %
        \coordinate (e1) at (54, 106); %
        \coordinate (e2) at (31, 98); %
        \coordinate (e3) at (67, 66);
        \coordinate (l1) at (52, 123); %
        \coordinate (l2) at (15.5, 100);
        \coordinate (l3) at (50, 49);
      \end{scope}
      \act{rolllo}{s}{e2}
      \act{rolllo}{s}{e3}
      \act{roll}{s}{e1}
      \path[roll] (s) circle (0.45mm);
      \node[cand] at (l1) {$\tau^1$};
      \node[candlo] at (l2) {$\tau^2$};
      \node[candlo] at (l3) {$\tau^3$};
    \end{scope}
  \end{tikzpicture}
  \caption{\textbf{Illustration of the granularity mismatch.} Frames from RoboTwin 2.0, placing two shoes into a shoebox. (a) Existing progress models regress global scores across coarse stages of a trajectory. (b) In contrast, test-time steering evaluates candidate rollouts, $\tau^1, \tau^2, \tau^3,$ that share an execution history and branch locally at $o_t$ (right), demanding fine-grained preference ranking.}
  \label{fig:granularity}
\end{figure}
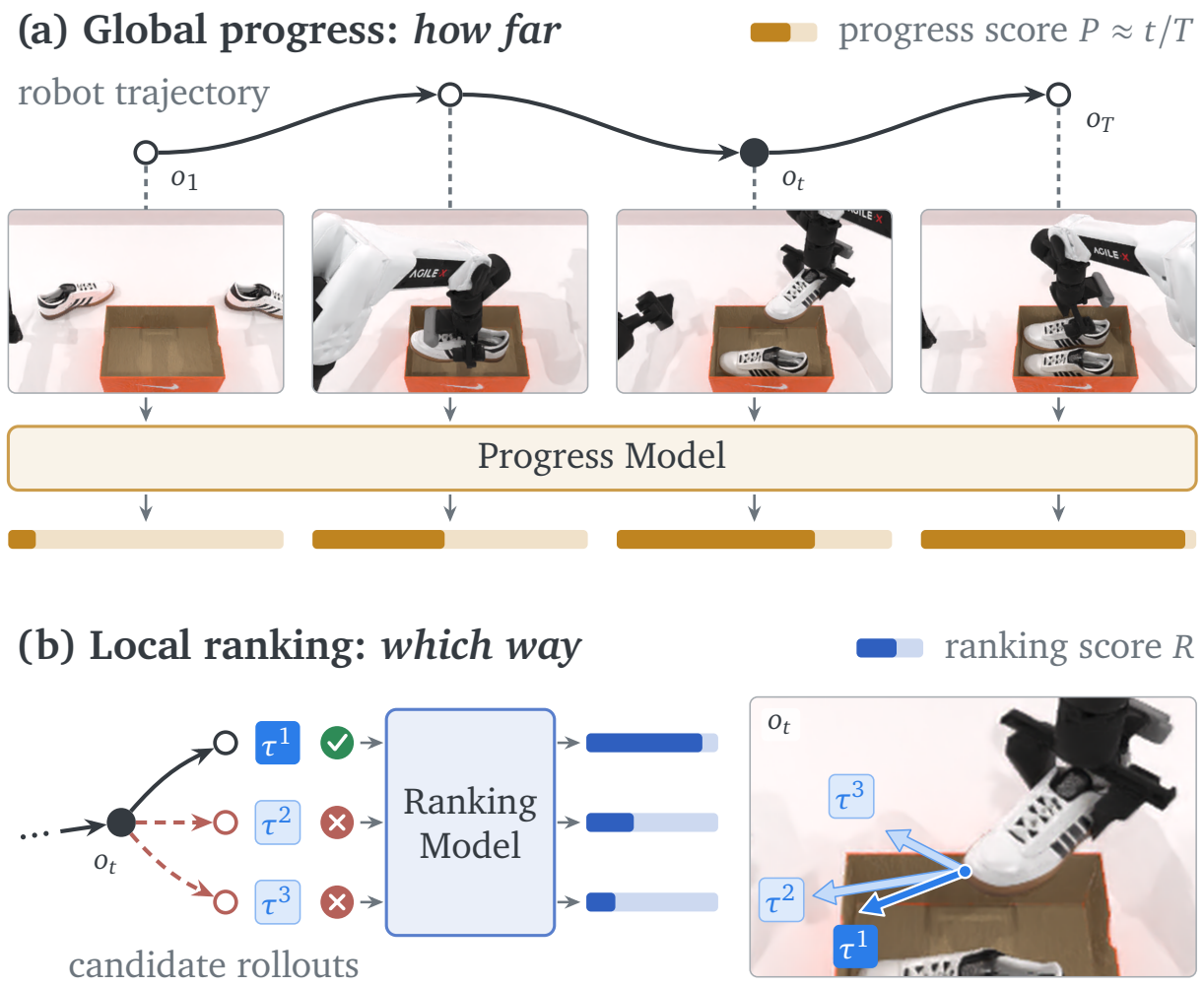

Generative policies such as vision-language-action (VLA) models~\cite{black2024pi0,pi05,octo2024} and world action models (WAM)~\cite{bi2025motus,li2026lingbotva,ye2026dreamzero} generate stochastic action sequences conditioned on observations and task instructions, achieving strong empirical performance across diverse manipulation tasks.
Yet in practice, minor local deviations within a single action chunk can still trigger imprecise movements, missed grasps, or unstable placements that compound into task failure. Selecting higher-quality action samples from multiple candidates prior to execution therefore offers a direct path to improving the deployment reliability of pretrained generative policies.

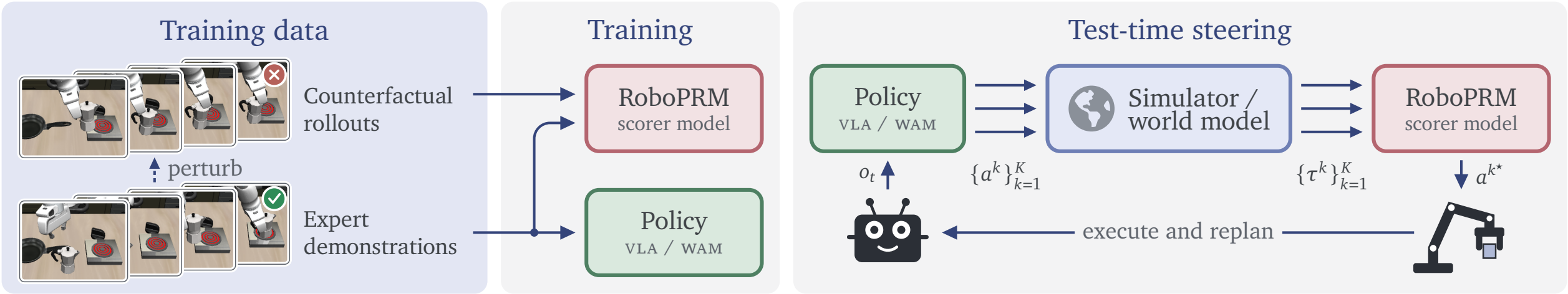
\begin{figure*}[t]
  \centering
  \definecolor{fwnavy}{HTML}{34447A} %
  \definecolor{fwtext}{HTML}{3F4347}
  \definecolor{fwmuted}{HTML}{5E636B}
  \definecolor{fwicon}{HTML}{2B2F36} %
  \definecolor{fwglobe}{HTML}{8A9099}
  \definecolor{fwpaneld}{HTML}{E3E6F3} %
  \definecolor{fwpanel}{HTML}{F3F3F4} %
  \definecolor{fwrose}{HTML}{B4656F} \definecolor{fwrosefill}{HTML}{F2E2E4} %
  \definecolor{fwsage}{HTML}{4E8062} \definecolor{fwsagefill}{HTML}{DAE9DE} %
  \definecolor{fwslate}{HTML}{6E7FB5} \definecolor{fwslatefill}{HTML}{E4E8F6} %
  \definecolor{fwfail}{HTML}{B5615A}
  \def\yt{1.88} \def\yb{0.5} \def\bh{0.95}
  \def\fw{1.2} \def\fh{0.9} %
  \def\fdx{0.6} \def\fdy{0.065} %
  \def\fx{0.2} %
  \def\frm#1#2#3{%
    \begin{scope}
      \clip[rounded corners=1.5pt] ({#1}, {#2-0.5*\fh}) rectangle ++(\fw, \fh);
      \node[inner sep=0pt, anchor=south west] at ({#1}, {#2-0.5*\fh})
        {\includegraphics[width=\fw cm, height=\fh cm]{figs/1_intro/framework_strips/#3}};
    \end{scope}
    \draw[white, line width=1.5pt, rounded corners=1.5pt] ({#1}, {#2-0.5*\fh}) rectangle ++(\fw, \fh);
    \draw[fwmuted, line width=0.3pt, rounded corners=1.5pt] ({#1}, {#2-0.5*\fh}) rectangle ++(\fw, \fh);}
  \begin{tikzpicture}[x=1cm, y=1cm, font=\footnotesize, text=fwtext,
      seg/.style={-{Triangle[length=1.7mm, width=1.5mm]}, line width=0.8pt, draw=fwnavy},
      cnd/.style={seg, -{Triangle[length=1.4mm, width=1.2mm]}},
      deriv/.style={seg, -{Triangle[length=1.3mm, width=1.1mm]}, dash pattern=on 1.3pt off 1pt},
      panel/.style={fill=#1, rounded corners=4pt},
      ttl/.style={font=\normalsize, text=fwnavy, inner sep=0pt},
      note/.style={font=\footnotesize, text=fwmuted},
      ok/.pic={\fill[white] (0,0) circle (0.14); \fill[gaingreen] (0,0) circle (0.115);
        \draw[white, line width=0.7pt, line cap=round, line join=round] (-0.055,0.0) -- (-0.015,-0.045) -- (0.06,0.05);},
      bad/.pic={\fill[white] (0,0) circle (0.14); \fill[fwfail] (0,0) circle (0.115);
        \draw[white, line width=0.7pt, line cap=round] (-0.045,-0.045) -- (0.045,0.045) (-0.045,0.045) -- (0.045,-0.045);},
      blk/.style 2 args={draw=#1, fill=#2, rounded corners=4pt, line width=1.2pt, align=center, inner sep=2pt},
      robohead/.pic={
        \draw[fwicon, line width=0.9pt, line cap=round] (-0.14, 0.19) -- (-0.20, 0.34) (0.14, 0.19) -- (0.20, 0.34);
        \fill[fwicon] (-0.20, 0.34) circle (0.045) (0.20, 0.34) circle (0.045);
        \draw[fwicon, line width=1.4pt, line cap=round] (-0.36, -0.05) -- (-0.43, -0.05) (0.36, -0.05) -- (0.43, -0.05);
        \fill[fwicon, rounded corners=2.4pt] (-0.37, -0.33) rectangle (0.37, 0.20);
        \fill[white] (-0.15, 0.03) circle (0.1) (0.15, 0.03) circle (0.1);
        \fill[fwicon] (-0.15, 0.03) circle (0.045) (0.15, 0.03) circle (0.045);
        \draw[white, line width=0.9pt, line cap=round] (-0.10, -0.16) to[bend right=40] (0.10, -0.16);},
      link/.style={draw=fwicon, line width=3.2pt, line cap=round},
      arm/.pic={
        \fill[fwicon, rounded corners=0.8pt] (-0.58, 0) rectangle (-0.10, 0.12);
        \draw[link] (-0.34, 0.10) -- (-0.34, 0.30) -- (-0.12, 0.79) -- (0.34, 0.66) -- (0.34, 0.55);
        \fill[fwslate!55!white, draw=fwicon, line width=0.5pt] (0.265, 0.18) rectangle (0.415, 0.35);
        \draw[fwicon, line width=2.0pt, line cap=round] (0.215, 0.44) -- (0.215, 0.31) (0.465, 0.44) -- (0.465, 0.31);
        \fill[fwicon, rounded corners=0.8pt] (0.16, 0.44) rectangle (0.52, 0.55);
        \fill[white] (-0.34, 0.30) circle (0.04) (-0.12, 0.79) circle (0.04) (0.34, 0.66) circle (0.035);}]
    \fill[panel=fwpaneld] (0, -0.18) rectangle (5.4, 3.07);
    \fill[panel=fwpanel] (5.55, -0.18) rectangle (8.65, 3.07);
    \fill[panel=fwpanel] (8.8, -0.18) rectangle (17.4, 3.07);
    \node[ttl] at (2.7, 2.73) {Training data};
    \node[ttl] at (7.1, 2.73) {Training};
    \node[ttl] at (13.1, 2.73) {Test-time steering};
    \foreach \i in {3, 2, 1, 0} {\frm{\fx+\i*\fdx}{\yt+(\i-1.5)*\fdy}{cf_\i.png}}
    \foreach \i in {3, 2, 1, 0} {\frm{\fx+\i*\fdx}{\yb+(\i-1.5)*\fdy}{demo_\i.png}}
    \pic at ({\fx+3*\fdx+\fw-0.17}, {\yt+1.5*\fdy+0.5*\fh-0.17}) {bad};
    \pic at ({\fx+3*\fdx+\fw-0.17}, {\yb+1.5*\fdy+0.5*\fh-0.17}) {ok};
    \node[anchor=west, align=left, inner sep=0pt] at (3.35, \yt) {Counterfactual\\rollouts};
    \node[anchor=west, align=left, inner sep=0pt] at (3.35, \yb) {Expert\\demonstrations};
    \draw[deriv] (1.7, 1.06) -- (1.7, 1.34);
    \node[note, anchor=west, inner sep=0pt] at (1.84, 1.2) {perturb};
    \node[blk={fwrose}{fwrosefill}, minimum width=1.95cm, minimum height=\bh cm] (sa) at (7.475, \yt) {{\small RoboPRM}\\[-1pt]{\scriptsize\textcolor{fwmuted}{scorer model}}};
    \node[blk={fwsage}{fwsagefill}, minimum width=1.95cm, minimum height=\bh cm] (pa) at (7.475, \yb) {{\small Policy}\\[-1pt]{\scriptsize\textcolor{fwmuted}{\textsc{vla / wam}}}};
    \draw[seg] (5.24, \yt+0.16) -- (6.38, \yt+0.16);
    \draw[seg] (5.24, \yb) -- (6.38, \yb);
    \draw[seg, rounded corners=5pt] (5.92, \yb) -- (5.92, \yt-0.16) -- (6.38, \yt-0.16);
    \fill[fwnavy] (5.92, \yb) circle (1.3pt);
    \node[blk={fwsage}{fwsagefill}, minimum width=1.7cm, minimum height=\bh cm] (pb) at (9.85, \yt) {{\small Policy}\\[-1pt]{\scriptsize\textcolor{fwmuted}{\textsc{vla / wam}}}};
    \node[blk={fwslate}{fwslatefill}, minimum width=2.7cm, minimum height=\bh cm] (wm) at (12.975, \yt) {};
    \node[inner sep=0pt, text=fwglobe] at (12.115, \yt) {\fontsize{15}{15}\selectfont\faGlobeAmericas};
    \node[anchor=west, align=left, inner sep=0pt] at (12.515, \yt) {\small Simulator /\\[-1.5pt]\small world model};
    \node[blk={fwrose}{fwrosefill}, minimum width=1.95cm, minimum height=\bh cm] (sb) at (16.225, \yt) {{\small RoboPRM}\\[-1pt]{\scriptsize\textcolor{fwmuted}{scorer model}}};
    \foreach \dy in {0.26, 0, -0.26} {
      \draw[cnd] (10.82, \yt+\dy) -- (11.505, \yt+\dy);
      \draw[cnd] (14.445, \yt+\dy) -- (15.13, \yt+\dy);
    }
    \node[inner sep=0pt] at (11.1625, \yt-0.74) {$\{a^k\}_{k=1}^{K}$};
    \node[inner sep=0pt] at (14.7875, \yt-0.74) {$\{\tau^k\}_{k=1}^{K}$};
    \pic at (9.85, \yb) {robohead};
    \pic[scale=0.92] at (16.225, 0.05) {arm};
    \draw[seg] (9.85, 0.98) -- (9.85, \yt-0.5*\bh-0.1);
    \node[anchor=east, inner sep=0pt] at (9.74, 1.14) {$o_t$};
    \draw[seg] (16.225, \yt-0.5*\bh-0.1) -- (16.225, 0.98);
    \node[anchor=west, inner sep=0pt] at (16.38, 1.16) {$a^{k^\star}$};
    \draw[seg] (15.7, \yb) -- (10.45, \yb);
    \node[note, fill=fwpanel, inner sep=2.5pt] at (13.08, \yb) {execute and replan};
  \end{tikzpicture}
  \caption{\textbf{Test-time steering with RoboPRM.}  RoboPRM learns from expert demonstrations and perturbed counterfactual rollouts. At test time, a simulator or world model rolls out $K$ candidates, and RoboPRM selects the best one to execute.}
  \label{fig:framework}
\end{figure*}

Test-time steering addresses this challenge during closed-loop deployment without retraining the model~\cite{vgps,cui2026dreamsteer}. As shown in \cref{fig:framework},
at each decision step, the policy proposes multiple candidate action sequences, which are rolled out over short horizons using a simulator~\cite{vlaps} or world model~\cite{forewarn,cui2026dreamsteer}.
A progress model, which evaluates task completion from visual observations and language instructions~\cite{gvl,zhang2025rewind,liang2026robometer}, then scores the resulting rollouts, enabling selection strategies such as best-of-$N$ to execute candidates more likely to succeed. Prior studies confirm that ranking candidate rollouts based on estimated task progress substantially boosts manipulation performance~\cite{forewarn,cui2026dreamsteer}.

This paradigm raises a fundamental question: \textit{what makes an effective progress model for test-time steering?} At any decision step, candidate rollouts share the same execution history and current observation, spanning only \emph{a brief future} within the same subtask stage. An effective progress model therefore cannot rely on coarse stage transitions; it must reliably rank candidates by capturing the subtle yet consequential visual differences induced by the local sampling variations about the brief future.

We argue that existing progress models and test-time steering are mismatched in granularity: the former measure \textit{how far} a task has advanced (\cref{fig:granularity}a), whereas the latter must decide \textit{which way} to go next (\cref{fig:granularity}b).
Most prior progress models regress an absolute progress score, typically derived from the normalized timestamps of successful trajectories and predicted on sparsely sampled frames~\cite{zhang2025rewind,liang2026robometer}, and are evaluated by their alignment with global temporal progress~\cite{gvl}.
Recent works such as Robometer~\cite{liang2026robometer} and Robot Critics~\cite{robotcritics} take an important step beyond scalar regression by introducing preference prediction, yet their preference pairs are drawn from separate episodes, which share at most the initial state, rather than from rollouts that branch from a shared intermediate state. Moreover, Robot Critics collects its failed trajectories from rollouts of the target policy, tailoring the critic to the failure modes of that specific policy and hindering its generalization.

To mitigate this granularity mismatch, we present a \textbf{Robotics Progress Ranking Model (RoboPRM)}, which trains a progress model for both global progress estimation and local candidate ranking. To make the training data informative of \emph{which way}, we generate multiple local comparisons by perturbing intermediate states of an expert demonstration at varying scales, creating branching rollouts labeled by their task outcomes. Whereas existing progress models frequently misorder these local branches due to their high global, trajectory-level correlation, RoboPRM learns from both demonstration progress regression and counterfactual preference ranking to accurately distinguish local candidates while maintaining global progress accuracy. This supervision scheme is architecture-agnostic and works for both fine-tuning general vision-language models and training a specialized policy-steering model. Moreover, because the counterfactual branches are generated from demonstrations rather than any specific policy, a single RoboPRM can steer diverse generative policies without policy-specific retraining.

We evaluate RoboPRM both as a standalone scorer against existing progress models on LIBERO~\cite{libero}, and in closed-loop test-time steering on LIBERO-Long, LIBERO-Plus~\cite{liberoplus} Long, and RoboTwin~2.0~\cite{robotwin2}. RoboPRM ranks local candidates more accurately than existing progress models, and consistently improves the closed-loop success rates of policies with distinct architectures and action spaces, including under visual out-of-domain settings. These results indicate the importance of fine-grained local ranking in test-time steering. 
Our key contributions are summarized as follows:
\begin{itemize}
\item We reveal a granularity mismatch between global temporal progress models and local test-time steering. %
We show that strong global correlation does not necessarily translate into reliable local candidate ranking.
\item We introduce RoboPRM, which trains progress models with complementary supervision that combines global progress regression on demonstrations with local preference ranking on counterfactual rollouts. We synthesize the rollouts from perturbed demonstrations, giving rise to a progress model \emph{applicable to diverse policies}.
\item We show that a single RoboPRM serves as a plug-and-play test-time scorer for generative policies, improving closed-loop success across benchmarks under both in-domain and out-of-domain conditions. Trained in simulation, RoboPRM also demonstrates transferability to real-robot videos.
\end{itemize}

\section{Related Work}
\label{sec:related_work}

\noindent\textbf{Test-time policy steering.}
Test-time steering improves pretrained generative policies~\cite{rt2,octo2024,kim2024openvla,black2024pi0,pi05,bi2025motus,li2026lingbotva,ye2026dreamzero,kim2026cosmospolicy} by sampling multiple candidate actions and executing the most promising one~\cite{robomonkey,cover}.
Prior methods largely fall into two categories: one directly scores candidate action sequences without visual rollouts~\cite{vgps,robomonkey,rover,cover,vlaattc,tapsampling,mgselect,taco,tev}, whereas the other evaluates visual rollouts produced by simulators~\cite{vlaps,seal} or learned world models~\cite{forewarn,ups,gpc,vlareasoner,cui2026dreamsteer,dreamavoid}.
Action-scoring methods such as V-GPS~\cite{vgps}, which re-rank candidates with an offline reinforcement learning value function, avoid rollout overhead but remain tied to the action space of their training data.
Following the rollout-based paradigm, our approach operates on visual observations and thus remains agnostic to the policy's action representation; rather than refining candidate generation~\cite{wang2025itps,dynaguide,vls,progressvla}, forward dynamics~\cite{curewm,ctrlworld}, or search algorithms~\cite{vlaps,vlareasoner}, we target the scoring bottleneck by training a progress model for local rollout ranking.

\noindent \textbf{Progress models.} Progress models estimate task progress from observations and a language instruction, which makes them a natural choice for rollout scoring.
Early work derives progress signals from pretrained representations: VIP~\cite{vip} and LIV~\cite{ma2023liv} learn value functions from human videos, and RoboCLIP~\cite{sontakke2023roboclip} uses the similarity scores of a video-language model as rewards.
GVL~\cite{gvl} shows that vision-language models can estimate progress in context without robot-specific training and introduces the value-order correlation metric.
Building on this finding, TOPReward~\cite{topreward} reads progress directly from the token probabilities of such models.
Dedicated models trained on large-scale data extend this ability to a broader range of tasks and embodiments~\cite{robodopamine,vlac,lee2026roboreward,liang2026robometer,rynnvalue} and handle long-horizon tasks by exploiting subtask structure~\cite{sarm,procvlm}.
At the other end of the data scale, ReWiND~\cite{zhang2025rewind} shows that a small set of demonstrations suffices to learn a language-conditioned reward that generalizes to new tasks.
Recent work complements these labels with comparisons constructed from rewound videos, mismatched instructions, or separate episodes~\cite{zhang2025rewind,liang2026robometer,robotcritics}; for instance, Robometer~\cite{liang2026robometer} leverages trajectory preferences to learn from failed trajectories, and Robot Critics~\cite{robotcritics} applies frame-pairwise supervision for test-time selection.
RoboPRM inherits progress regression and preference learning from this line of work and differs in the source of its comparisons: it learns from counterfactual rollouts that branch from a shared history.

\noindent\textbf{World models for robot control.}
World models predict futures from past observations and actions~\cite{ha2018worldmodels,hafner2023dreamerv3,hansen2024tdmpc2}.
In robotics, they can replace the simulator when rolling out candidate actions~\cite{unisim,worldeval,ctrlworld}, either in pixel space~\cite{cosmos,zhu2025irasim} or in latent space~\cite{zhou2024dinowm,lewm,assran2025vjepa2}.
World action models generate actions and futures jointly~\cite{bi2025motus,li2026lingbotva,ye2026dreamzero,kim2026cosmospolicy}, so each candidate comes with its own imagined rollout.
However, an imagined future does not always reflect the true outcome of an action; world models can predict success-like futures for failed actions~\cite{curewm}.
Our main experiments therefore roll out candidates in a simulator, and an additional experiment uses the futures imagined by a world action model.

\section{Progress Models in Test-Time Steering}
\label{sec:metrics}

\textbf{Problem setup.} We focus on test-time steering that selects among candidate actions by scoring their rollouts with a progress model.
At decision step $t$, a generative policy $\pi$ samples $K$ candidate action sequences $a^k_{t:t+H} \sim \pi(\cdot \mid o_{\le t}, \ell)$ given the observation history $o_{\le t}$ and the instruction $\ell$.
For each candidate, a simulator or world model $\mathcal{M}$ then produces the observations over a lookahead horizon of $H$ steps, yielding rollout $\tau^k = \mathcal{M}(o_t, a^k_{t:t+H}) = \hat{o}^k_{t+1:t+H}$.
The progress model $\phi$ scores each rollout, and the policy executes the first $E$ actions of the highest-scored candidate:
\begin{align}
  a^{k^\star}_{t:t+E}, \quad k^\star = \arg\max_{k}\, \phi(o_{\le t} \oplus \tau^k, \ell),
  \label{eq:select}
\end{align}
where $\oplus$ appends a rollout to the history.
The candidates of a decision step share the history $o_{\le t}$ and the horizon $H$, so they remain at a similar subtask stage and differ in subtle ways. The progress model for action selection therefore must be sensitive to the small local variation.

\noindent
\textbf{How far vs.\ which way?} A progress model can be assessed at two granularities (\cref{fig:granularity}).
Let $t' > t$ be two time steps of a successful episode, and let $\tau^i \succ \tau^j$ denote that local candidate rollout $i$ of a decision step leads to a better outcome than candidate rollout $j$.
The global and local properties are, respectively, 
\begin{align}
  \phi(o_{\le t'}, \ell) &> \phi(o_{\le t}, \ell), \label{eq:global} \\
  \phi(o_{\le t} \oplus \tau^i, \ell) &> \phi(o_{\le t} \oplus \tau^j, \ell). \label{eq:local}
\end{align}
Existing progress models are trained for the global property~\cite{zhang2025rewind,liang2026robometer,lee2026roboreward}, and the value-order correlation (VOC)~\cite{gvl} measures it along demonstrations. However, a good progress model is used locally to select \emph{which way}, i.e., by \cref{eq:select}. Knowing \emph{how far} from success does not necessarily translate to correct ranking of local rollouts because progress is not uniform in general. A successful trajectory could be slow at the beginning, and a failure might look promising until it fails in the end. 

\section{Method}
\label{sec:method}

To make our progress model perceptive to the subtle variations between candidate local rollouts while remaining aware of their success potential, we first construct local counterfactual data in simulation as a proxy for policy sampling at test time.
Using these data, we train a RoboPRM that jointly learns global progress prediction and fine-grained candidate ranking, and instantiate it on two backbones.
Finally, we apply the learned model in test-time steering to select the best action candidate for execution.

\subsection{Counterfactual rollout construction}
\label{sec:method_data}

At the test-time steering step $t$, the candidate inputs to the progress model, $\{o_{\le t} \oplus \tau^k\}_{k=1}^K$, share the common history $o_{\le t}$ and differ only in their subsequent rollouts. The key to our approach is to construct training data for the progress model in this way, and we decouple the rollouts $\{\tau^k\}$ from any particular policy so that the learned progress model can steer a variety of policies. 

\begin{figure}[t]
  \centering
  \definecolor{dcink}{HTML}{343A40}
  \definecolor{dcmuted}{HTML}{6C757D}
  \definecolor{dcfail}{HTML}{B5615A}
  \begin{tikzpicture}[x=1cm, y=1cm, font=\footnotesize, text=dcink,
      dot/.style={circle, draw=dcink, fill=white, line width=0.7pt, inner sep=0pt, minimum size=4.2pt},
      ndot/.style={dot, draw=dcfail},
      fork/.style={dot, fill=dcink, minimum size=5pt},
      seg/.style={-{Stealth[length=1.5mm, width=1.2mm]}, line width=0.8pt, draw=dcink},
      neg/.style={seg, draw=dcfail, dash pattern=on 2.2pt off 1.5pt},
      obs/.style={font=\scriptsize, inner sep=0pt},
      ttl/.style={anchor=west, font=\fontsize{8.5}{10}\selectfont, inner xsep=0pt},
      note/.style={font=\footnotesize, text=dcmuted},
      chip/.style={rounded corners=2pt, draw=dcfail, dash pattern=on 2.2pt off 1.5pt, line width=0.5pt, inner sep=2.5pt,
        text height=1.5ex, text depth=0.4ex},
      ok/.pic={\fill[gaingreen] (0,0) circle (0.115);
        \draw[white, line width=0.7pt, line cap=round, line join=round] (-0.055,0.0) -- (-0.015,-0.045) -- (0.06,0.05);},
      bad/.pic={\fill[dcfail] (0,0) circle (0.115);
        \draw[white, line width=0.7pt, line cap=round] (-0.045,-0.045) -- (0.045,0.045) (-0.045,0.045) -- (0.045,-0.045);}]
    \def\pw{4.03} \def\ph{2.55}
    \def\rg{2.95} %
    \begin{scope}[shift={(0, \rg)}]
      \node[ttl] at (0, 2.41) {(a) Mismatched instruction};
      \node[dot] (a0) at (0.55, 1.4) {};
      \node[dot] (a1) at (1.5, 1.8) {};
      \node[dot] (a2) at (2.55, 1.85) {};
      \node[dot] (a3) at (3.45, 1.5) {};
      \draw[seg] (a0) to[bend left=12] (a1);
      \draw[seg] (a1) to[bend left=8] (a2);
      \draw[seg] (a2) to[bend left=12] (a3);
      \node[obs] at (0.25, 1.37) {$o_1$};
      \node[obs] at (3.78, 1.47) {$o_T$};
      \node[chip] (l2) at (1.9, 0.85) {mismatched instruction $\ell'$};
      \pic at ($(l2.east)+(0.22, 0)$) {bad};
      \node[note] at (0.5*\pw, 0.25) {same video, instruction swapped};
    \end{scope}
    \begin{scope}[shift={(\pw+0.27, \rg)}]
      \node[ttl] at (0, 2.41) {(b) Video rewind};
      \node[dot] (b0) at (0.5, 1.05) {};
      \node[dot] (b1) at (1.45, 1.55) {};
      \node[dot] (b2) at (2.5, 1.75) {};
      \node[dot] (b3) at (3.4, 1.45) {};
      \draw[seg] (b0) to[bend left=12] (b1);
      \draw[seg] (b1) to[bend left=8] (b2);
      \draw[seg] (b2) to[bend left=12] (b3);
      \node[ndot] (r2) at (2.49, 1.5) {};
      \node[ndot] (r1) at (1.45, 1.295) {};
      \draw[neg] (b3) to[bend left=10] (r2);
      \draw[neg] (r2) to[bend left=6] (r1);
      \pic at (1.45, 0.99) {bad};
      \node[obs] at (0.2, 1.02) {$o_1$};
      \node[obs] at (3.72, 1.42) {$o_t$};
      \node[note] at (0.5*\pw, 0.25) {same video, played backward};
    \end{scope}
    \begin{scope}[shift={(0, 0)}]
      \node[ttl] at (0, 2.41) {(c) Failed/suboptimal trajectory};
      \node[dot] (c0) at (0.5, 1.15) {};
      \node[dot] (s1) at (1.35, 1.7) {};
      \node[dot] (s2) at (2.4, 1.95) {};
      \node[dot] (s3) at (3.35, 1.8) {};
      \draw[seg] (c0) to[bend left=10] (s1);
      \draw[seg] (s1) to[bend left=8] (s2);
      \draw[seg] (s2) to[bend left=8] (s3);
      \pic at (3.68, 1.8) {ok};
      \node[obs] at (0.2, 1.12) {$o_1$};
      \node[obs] at (3.38, 2.06) {$o_T$};
      \node[ndot] (f1) at (1.4, 0.82) {};
      \node[ndot] (f2) at (2.35, 1.15) {};
      \node[ndot] (f3) at (3.3, 0.78) {};
      \draw[neg] (c0) to[bend right=10] (f1);
      \draw[neg] (f1) to[bend left=14] (f2);
      \draw[neg] (f2) to[bend left=14] (f3);
      \pic at (3.63, 0.78) {bad};
      \node[note] at (0.5*\pw, 0.25) {separate episodes, same task};
    \end{scope}
    \begin{scope}[shift={(\pw+0.27, 0)}]
      \node[ttl, font=\fontsize{8.5}{10}\selectfont\bfseries] at (0, 2.41) {(d) Counterfactual branching};
      \node[dot] (d0) at (0.5, 1.3) {};
      \node[fork] (d1) at (1.15, 1.42) {};
      \node[dot] (d2) at (1.95, 1.47) {};
      \node[fork] (d3) at (2.7, 1.42) {};
      \node[dot] (d4) at (3.45, 1.3) {};
      \draw[seg] (d0) to[bend left=6] (d1);
      \draw[seg] (d1) to[bend left=5] (d2);
      \draw[seg] (d2) to[bend left=5] (d3);
      \draw[seg] (d3) to[bend left=6] (d4);
      \pic at (3.78, 1.3) {ok}; %
      \foreach \f/\x in {d1/1.8, d3/3.35} {
        \node[ndot] (u\f) at (\x, 2.02) {};
        \node[ndot] (v\f) at (\x, 0.82) {};
        \draw[neg] (\f) to[bend left=14] (u\f);
        \draw[neg] (\f) to[bend right=14] (v\f);
        \pic at (\x+0.3, 2.07) {bad};
        \pic at (\x+0.3, 0.77) {bad};
      }
      \node[obs] at (0.2, 1.27) {$o_1$};
      \node[obs] at (0.98, 1.14) {$o_t$};
      \node[obs, font=\fontsize{7.5}{9}\selectfont, text=dcfail] at (1.19, 1.96) {$\tau^n$};
      \node[obs] at (3.53, 1.57) {$o_T$};
      \node[note] at (0.5*\pw, 0.25) {same history, different actions};
    \end{scope}
  \end{tikzpicture}
  \DeclareRobustCommand{\dcbadmark}{\tikz[baseline=-0.7ex]{\fill[dcfail] (0,0) circle (0.115);
    \draw[white, line width=0.7pt, line cap=round] (-0.045,-0.045) -- (0.045,0.045) (-0.045,0.045) -- (0.045,-0.045);}}
  \caption{\textbf{Constructing comparisons for progress models.}
  Existing constructions (a--c) augment a single video or pair separate episodes, whereas \textbf{ours (d)} compares alternative actions that branch from the same state.
  \dcbadmark\ marks the inferior sample.}
  \label{fig:data_construction}
\end{figure}
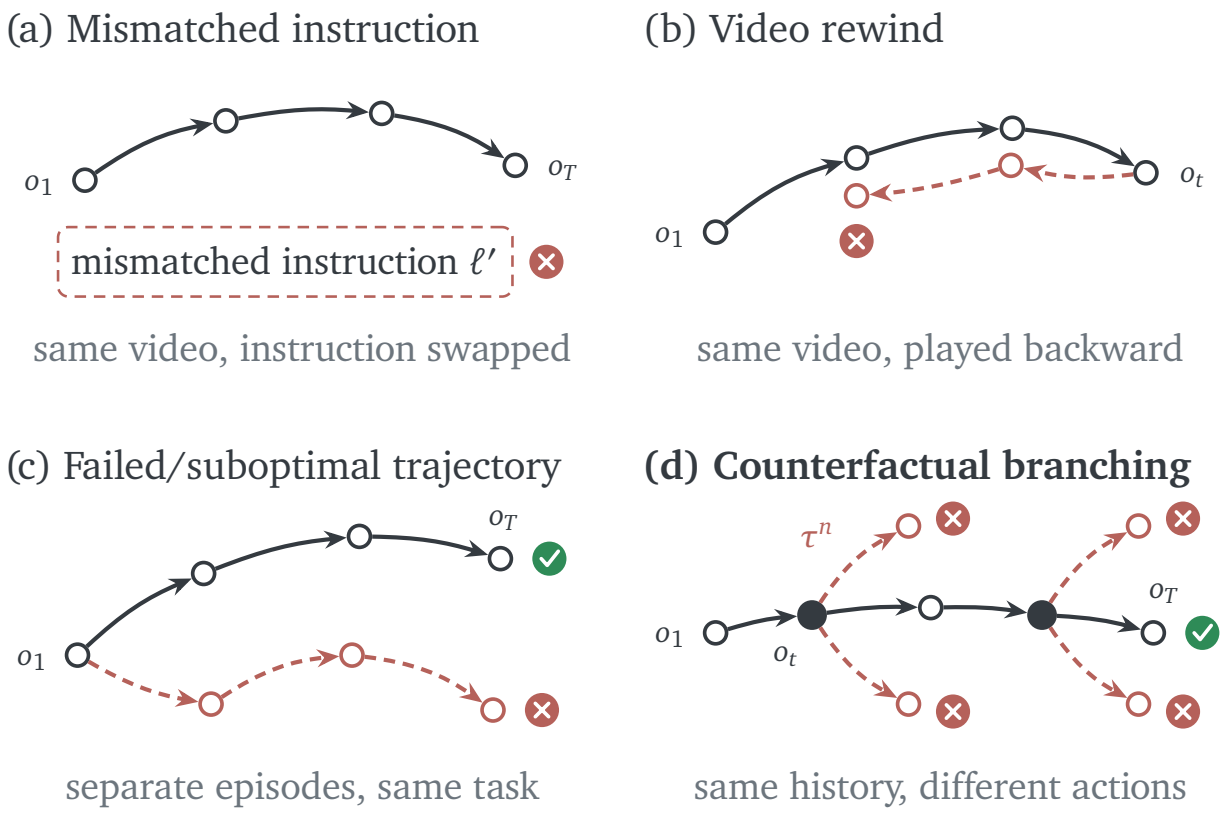

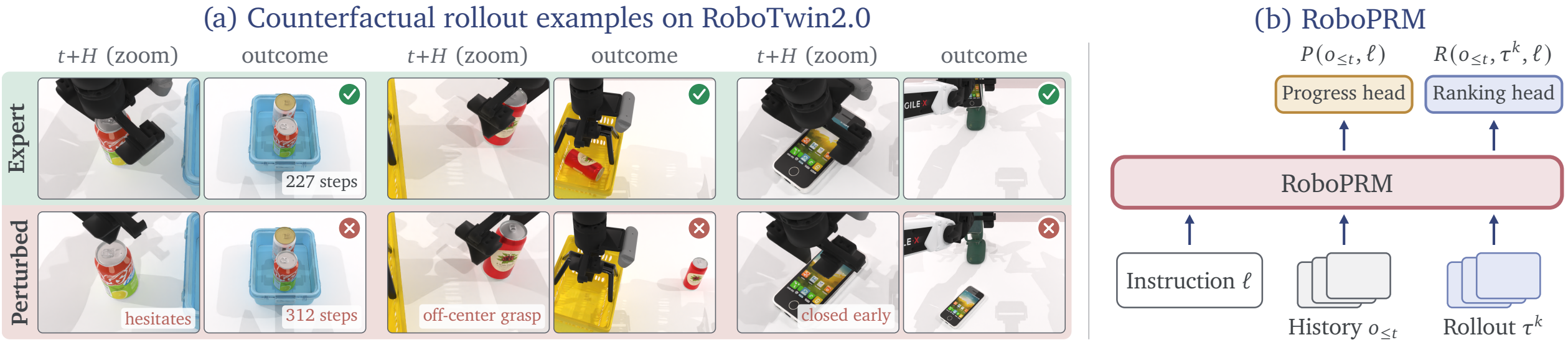
\begin{figure*}[t]
  \centering
  \definecolor{fwnavy}{HTML}{34447A} %
  \definecolor{fwtext}{HTML}{3F4347}
  \definecolor{fwmuted}{HTML}{5E636B}
  \definecolor{fwrose}{HTML}{B4656F} \definecolor{fwrosefill}{HTML}{F2E2E4} %
  \definecolor{fwamber}{HTML}{B98A3E} \definecolor{fwamberfill}{HTML}{F6ECD8} %
  \definecolor{fwslate}{HTML}{6E7FB5} \definecolor{fwslatefill}{HTML}{E4E8F6} %
  \definecolor{fwfail}{HTML}{B5615A}
  \def\fw{1.78} \def\fh{1.335} %
  \def\gw{0.05} \def\gg{0.24} %
  \def\lx{0.40} %
  \def\bp{0.07} %
  \def\ye{1.475} \def\yq{0} %
  \def\mfrm#1#2#3{%
    \begin{scope}
      \clip[rounded corners=1.5pt] ({#1}, {#2}) rectangle ++(\fw, \fh);
      \node[inner sep=0pt, anchor=south west] at ({#1}, {#2})
        {\includegraphics[width=\fw cm, height=\fh cm]{figs/4_method/rollout_demo_rt/#3}};
    \end{scope}
    \draw[fwmuted, line width=0.3pt, rounded corners=1.5pt] ({#1}, {#2}) rectangle ++(\fw, \fh);}
  \begin{tikzpicture}[x=1cm, y=1cm, font=\footnotesize, text=fwtext,
      seg/.style={-{Triangle[length=1.7mm, width=1.5mm]}, line width=0.8pt, draw=fwnavy},
      ttl/.style={font=\normalsize, text=fwnavy, inner sep=0pt},
      note/.style={font=\footnotesize, text=fwmuted},
      why/.style={anchor=south east, font=\fontsize{6}{7}\selectfont, text=fwfail, fill=white, fill opacity=0.85,
        text opacity=1, rounded corners=1pt, inner sep=1.2pt},
      ok/.pic={\fill[white] (0,0) circle (0.14); \fill[gaingreen] (0,0) circle (0.115);
        \draw[white, line width=0.7pt, line cap=round, line join=round] (-0.055,0.0) -- (-0.015,-0.045) -- (0.06,0.05);},
      bad/.pic={\fill[white] (0,0) circle (0.14); \fill[fwfail] (0,0) circle (0.115);
        \draw[white, line width=0.7pt, line cap=round] (-0.045,-0.045) -- (0.045,0.045) (-0.045,0.045) -- (0.045,-0.045);},
      blk/.style 2 args={draw=#1, fill=#2, rounded corners=4pt, line width=1.2pt, align=center, inner sep=2pt},
      arr/.style={-{Triangle[length=1.05mm, width=1.0mm]}, line width=0.8pt, draw=fwnavy},
      head/.style 2 args={draw=#1, fill=#2, rounded corners=2.5pt, line width=0.8pt, inner sep=0pt,
        minimum width=1.5cm, minimum height=0.4cm, font=\scriptsize}]
    \node[ttl] at (5.89, 3.45) {(a) Counterfactual rollout examples on RoboTwin2.0};
    \begin{scope}
      \clip[rounded corners=2.5pt] (0, \yq-\bp) rectangle ({\lx+3*(2*\fw+\gw)+2*\gg+\bp}, \ye+\fh+\bp);
      \fill[gaingreen!18] (0, \ye-\bp) rectangle ({\lx+3*(2*\fw+\gw)+2*\gg+\bp}, \ye+\fh+\bp);
      \fill[fwfail!21] (0, \yq-\bp) rectangle ({\lx+3*(2*\fw+\gw)+2*\gg+\bp}, \ye-\bp);
    \end{scope}
    \node[rotate=90, inner sep=0pt] at (0.19, \ye+0.5*\fh) {\textbf{Expert}};
    \node[rotate=90, inner sep=0pt] at (0.19, \yq+0.5*\fh) {\textbf{Perturbed}};
    \foreach \grp/\why/\pb/\te/\tp [count=\i from 0] in {time/{hesitates}/bad/{227 steps}/{312 steps},
        where/{off-center grasp}/bad/{}/{}, when/{closed early}/bad/{}/{}} {
      \pgfmathsetmacro{\gx}{\lx+\i*(2*\fw+\gw+\gg)}
      \node[note, anchor=base, inner sep=0pt] at (\gx+0.5*\fw, \ye+\fh+\bp+0.1) {$t{+}H$ (zoom)};
      \node[note, anchor=base, inner sep=0pt] at (\gx+1.5*\fw+\gw, \ye+\fh+\bp+0.1) {outcome};
      \mfrm{\gx}{\ye}{\grp_expert_h.png}
      \mfrm{\gx+\fw+\gw}{\ye}{\grp_expert_end.png}
      \mfrm{\gx}{\yq}{\grp_pert_h.png}
      \mfrm{\gx+\fw+\gw}{\yq}{\grp_pert_end.png}
      \pic at (\gx+2*\fw+\gw-0.18, \ye+\fh-0.18) {ok};
      \pic at (\gx+2*\fw+\gw-0.18, \yq+\fh-0.18) {\pb};
      \node[why] at (\gx+\fw-0.04, \yq+0.04) {\why};
      \ifx\te\empty\else
        \node[why, text=fwtext] at (\gx+2*\fw+\gw-0.04, \ye+0.04) {\te};
        \node[why] at (\gx+2*\fw+\gw-0.04, \yq+0.04) {\tp};
      \fi
    }
    \draw[fwmuted!40, line width=0.4pt] (11.97, -0.07) -- (11.97, 3.2);
    \begin{scope}[shift={(12.18, 0)}]
      \node[ttl] at (2.55, 3.45) {(b) RoboPRM};
      \node[draw=fwmuted, fill=white, line width=0.5pt, rounded corners=2.5pt, inner sep=0pt, minimum width=1.6cm,
        minimum height=0.6cm] at (0.9, 0.58) {Instruction $\ell$};
      \foreach \i in {0, 1, 2} {
        \draw[fwmuted, fill=fwmuted!9, line width=0.5pt, rounded corners=1.5pt] ({2.09+\i*0.16}, {0.28+\i*0.05}) rectangle ++(0.7, 0.5);
        \draw[fwslate, fill=fwslatefill, line width=0.5pt, rounded corners=1.5pt] ({3.74+\i*0.16}, {0.28+\i*0.05}) rectangle ++(0.7, 0.5);
      }
      \node[anchor=base, inner sep=0pt] at (2.6, -0.02) {History $o_{\le t}$};
      \node[anchor=base, inner sep=0pt] at (4.25, -0.02) {Rollout $\tau^k$};
      \foreach \x in {0.9, 2.6, 4.25} {\draw[arr] (\x, 0.97) -- (\x, 1.31);}
      \node[blk={fwrose}{fwrosefill}, minimum width=4.95cm, minimum height=0.56cm] at (2.525, 1.66) {\small RoboPRM};
      \draw[arr] (2.6, 2.01) -- (2.6, 2.35);
      \draw[arr] (4.25, 2.01) -- (4.25, 2.35);
      \node[head={fwamber}{fwamberfill}] at (2.6, 2.63) {Progress head};
      \node[head={fwslate}{fwslatefill}] at (4.25, 2.63) {Ranking head};
      \node[anchor=base, inner sep=0pt] at (2.6, \ye+\fh+\bp+0.12) {$P(o_{\le t}, \ell)$};
      \node[anchor=base, inner sep=0pt] at (4.25, \ye+\fh+\bp+0.12) {$R(o_{\le t}, \tau^k, \ell)$};
    \end{scope}
  \end{tikzpicture}
  \caption{\textbf{Counterfactual rollouts and the design of RoboPRM.}
  (a) On RoboTwin~2.0, the expert and a perturbed rollout from the same $o_t$ differ only subtly at $t{+}H$, and the perturbed one finishes later or fails after continued execution.
  (b) Overview of RoboPRM.}
  \label{fig:method}
\end{figure*}

Concretely, we branch from intermediate states of an expert demonstration in simulation and execute alternative actions, illustrated in \cref{fig:data_construction}d. Given a successful demonstration with observations $o_{1:T}$ and expert actions $a_{1:T}$ over $T$ steps, we segment it into subgoals at the steps where the goal predicates of the task first hold in the simulator state~\cite{mandlekar2023mimicgen}.
Within each subgoal, we select branch steps $t$ at fixed offsets from events detected in the gripper commands~\cite{dai2024racer} and in the object and joint states: before grasping, during transport, before placing, and, for articulated objects, before contact and during joint motion.
We save the full simulator state at each branch step, so that all rollouts from the same step initialize identically.
At each branch step, we perturb the expert actions 
$a_{t:t+H}$ over the lookahead horizon of $H$ steps into $N$ counterfactual sequences $\hat{a}^n_{t:t+H}$, $n = 1, \dots, N$.
The perturbations change where the end effector moves, when the gripper actuates, and how far the motion advances, each at multiple magnitudes. We show construction examples on RoboTwin~2.0 in \cref{fig:method}a.

Starting from the same observation $o_t$, the simulator $\mathcal{M}$ executes the expert and perturbed sequences,
\begin{equation}
  \tau^0 = \mathcal{M}(o_t, a_{t:t+H}), \quad \tau^n = \mathcal{M}(o_t, \hat{a}^n_{t:t+H}),
  \label{eq:cf_rollout}
\end{equation}
where $\tau^0$ is the expert rollout and $\tau^n$ is the $n$-th counterfactual rollout.
These rollouts form a group that shares the observation history $o_{\le t}$ and the lookahead horizon $H$, matching the candidates of a single decision step during test time. Moreover, they come from perturbed expert actions rather than any specific policy, leading to generalizable progress models in spirit similar to domain randomization~\cite{tobin2017domain,yue2019domain}. 

\noindent\textbf{Ranking and progress labels.}
After each rollout $\tau$, we continue the execution from the resulting state, using a scripted expert or the remaining demonstration actions, to measure its outcome.
For each rollout $i$ in a group, this yields a label $y^i \in \{0, 1\}$ indicating whether the subgoal succeeds, and the step $t^i$ at which it is first achieved.
We collect the preference pairs of a group in a set $\mathcal{P}$, where $(i, j) \in \mathcal{P}$ means that rollout $i$ is preferred over rollout $j$, that is, $\tau^i \succ \tau^j$:
\begin{align}
    \mathcal{P} = {} & \{(i, j) : y^i > y^j\} \nonumber \\
    \cup {} & \{(i, j) : y^i = y^j = 1,\ t^j - t^i \ge \Delta\}. \label{eq:pref_pairs}
\end{align}
These two terms compare outcome and completion time, where $\Delta$ is a margin on completion time.
Every pair in $\mathcal{P}$ thus compares two rollouts of the same group, ordered by an outcome measured in simulation, and provides direct ranking supervision for training.

Following prior works~\cite{zhang2025rewind,liang2026robometer}, every successful rollout also comes with ``free''  time-normalized progress, $t/T_s$, where $T_s$ is the step at which the task is first completed. 

\noindent\textbf{Comparison with prior constructions.}
As illustrated in \cref{fig:data_construction}, existing methods construct training comparisons either by augmenting a single video or by pairing separate episodes.
Pairing a video with a mismatched instruction in \cref{fig:data_construction}a teaches instruction grounding~\cite{zhang2025rewind,liang2026robometer}.
Playing the video backward in \cref{fig:data_construction}b teaches the temporal direction of progress~\cite{zhang2025rewind,liang2026robometer}.
Yet both operate on a single trajectory without comparing alternative actions.
Pairing a successful demonstration with a failed episode in \cref{fig:data_construction}c separates overall task outcomes, but the two episodes share at most their initial state~\cite{liang2026robometer,robotcritics}.
Because offline datasets record only a single continuation from any intermediate state $o_t$, none of these constructions directly supervises choosing among competing actions at an intermediate decision point.
Our counterfactual branching in \cref{fig:data_construction}d fills this gap by rolling out and comparing alternative continuations that share the same history up to $o_t$, span the same horizon $H$, and lead to distinct outcomes.

\subsection{Learning objectives}
\label{sec:method_loss}

Our objective combines global progress regression with local preference ranking, $\mathcal{L} = \mathcal{L}_{\text{progress}} + \mathcal{L}_{\text{rank}}$.
It supervises two model outputs: the global progress $P(o_{\le t}, \ell) \in [0, 1]$ and the local ranking score $R(o_{\le t}, \tau, \ell) \in \mathbb{R}$, which additionally reads the rollout $\tau$ of a candidate action sequence.

The progress loss regresses the time-normalized progress of successful demonstrations and drives the prediction to zero under a mismatched instruction~\cite{zhang2025rewind, liang2026robometer},
\begin{equation}
  \begin{aligned}
    \mathcal{L}_{\text{progress}} = {} & \big(P(o_{\le t}, \ell) - \min(t / T_s, 1)\big)^2 \\
    & + P(o_{\le t}, \ell')^2,
  \end{aligned}
  \label{eq:loss_global}
\end{equation}
where $\ell'$ is the instruction of a different task.
Prior work has noted that temporal labels are noisy proxies for task progress~\cite{urvc,procvlm}.
Our observation is orthogonal: even labels that perfectly reflect progress along a demonstration do not specify how to rank alternative futures that branch from the same state.
We therefore add a ranking loss, a pairwise logistic loss over the preference pairs $\mathcal{P}$ of a group (\cref{eq:pref_pairs}), averaged over groups,
\begin{equation}
  \mathcal{L}_{\text{rank}} = \frac{1}{|\mathcal{P}|} \sum_{(i, j) \in \mathcal{P}} \log\big(1 + \exp(R^j - R^i)\big),
  \label{eq:loss_rank}
\end{equation}
where $R^i = R(o_{\le t}, \tau^i, \ell)$ is the ranking score of rollout $i$.
The ranking score is comparable only within a group, while the progress loss supplies the absolute estimate of how far the task has advanced.

\subsection{RoboPRM}
\label{sec:method_arch}

The proposed data construction and learning objectives are agnostic to the model architecture.
To demonstrate this generality, we instantiate RoboPRM with two architectures: (i) a vision-language model (VLM), a common backbone of recent progress models~\cite{gvl,topreward,vlac,lee2026roboreward,liang2026robometer}, and (ii) a compact Q-Former-style model~\cite{li2023blip2} designed for efficient inference.
Both variants follow the same design, shown in \cref{fig:method}b: progress queries attend to the instruction and the history, ranking queries additionally attend to the candidate rollout, and two MLP heads decode them into the global progress and the local ranking score, respectively.
The detailed architectures are provided in \cref{sec:supp_model}.

\noindent\textbf{VLM variant.}
Following Robometer~\cite{liang2026robometer}, we build on Qwen3-VL~\cite{bai2025qwen3vl} and insert learnable query tokens into its input sequence: a progress token after each history frame and a single ranking token after the rollout frames.
The causal attention mask ensures that the progress tokens attend only to the instruction and history, whereas the ranking token has access to the entire sequence, including the rollout.
The two MLP heads decode the hidden states of these tokens.
We fine-tune the language model with LoRA~\cite{hu2022lora} and keep the vision encoder frozen.

\noindent\textbf{Q-Former variant.}
Test-time steering evaluates $K$ rollouts at every decision step, which makes the inference cost of the progress model part of the control loop.
We therefore design a lightweight variant that operates on features from two frozen encoders: V-JEPA~2.1~\cite{murlabadia2026vjepa21} for the observations and MiniLM~\cite{minilm, sentencebert} for the instruction.
A Q-Former-style network with two sets of learnable queries extracts information from these features through cross-attention, where the progress queries attend to the history features and the ranking queries to both the history and the rollout features.
Only the Q-Former and two MLP heads are trained.
The video features from history observations are computed once per decision step and shared across all candidates.

\noindent\textbf{Test-time steering.}\label{sec:method_selection}
At test time, the ranking score serves as the scoring function $\phi$ in \cref{eq:select}, and \cref{fig:framework} shows the workflow.
Since training relies on perturbations of demonstrations rather than a particular policy, a single trained model can effectively steer diverse generative policies.

\section{Experiments}
\label{sec:experiments}

We conduct comprehensive experiments to evaluate RoboPRM both as a standalone trajectory scorer and within closed-loop test-time steering. First, we benchmark existing progress models alongside RoboPRM on global progress alignment and local counterfactual ranking, examining the gap between macro-level progress estimation and fine-grained candidate discrimination. Second, we deploy RoboPRM in closed-loop control across multiple generative policies and manipulation suites under both in-domain and out-of-domain settings. Finally, we ablate the joint training objectives and model architectures, analyze how steering scales with the number of candidates, and examine whether RoboPRM transfers to real-robot videos.

\subsection{Experimental setup}
\label{sec:exp_data}

\noindent\textbf{Benchmarks and base policies.}
We test RoboPRM on both single-arm and bimanual manipulation benchmarks under in-domain and out-of-domain conditions.
Single-arm experiments use the MuJoCo-based LIBERO-Long~\cite{libero} and its out-of-domain extension LIBERO-Plus~\cite{liberoplus} Long, which perturbs multiple dimensions across the same 10 tasks.
Bimanual experiments use the 50 tasks in SAPIEN-based RoboTwin~2.0~\cite{robotwin2}, where standard clean scenes serve as the in-domain setting and randomized scenes form the out-of-domain clean-to-random setting.
Example frames of LIBERO and RoboTwin~2.0 are shown in \cref{fig:framework} and \cref{fig:method}a, respectively.
Across all benchmarks, we directly steer off-the-shelf policy checkpoints trained only on in-domain data: $\pi_0$~\cite{black2024pi0} and $\pi_{0.5}$~\cite{pi05} for LIBERO, and $\pi_{0.5}$ and X-VLA~\cite{xvla} for RoboTwin~2.0.
We evaluate 500 trials on LIBERO-Long, 2,519 perturbed trials on LIBERO-Plus Long, and 1,000 trials each on RoboTwin~2.0 clean and clean-to-random, and report mean success rates over three random seeds.
We additionally test the world action model Motus~\cite{bi2025motus} on a subset of five RoboTwin~2.0 tasks.

\noindent\textbf{RoboPRM training.}
We train a RoboPRM per benchmark using in-domain expert demonstrations and their simulated counterfactual rollouts, without any policy-generated trajectories.
For LIBERO, our counterfactual construction across the 40 tasks of LIBERO-Long, Goal, Object, and Spatial yields 1,501 branching groups totaling 19,237 rollouts; for RoboTwin~2.0, perturbing demonstrations in clean scenes produces 3,780 groups totaling 49,805 rollouts.
We optimize the progress regression loss on the publicly released expert demonstrations and the preference ranking loss on these counterfactual rollouts. 
The remaining training details are provided in \cref{sec:supp_model}.
Unless the VLM variant is explicitly specified, all experiments use the lightweight Q-Former variant for inference efficiency considerations. Both variants take as input four history frames and eight rollout frames evenly sampled over the action candidates' lookahead horizon.

\subsection{Does global progress imply local ranking?}
\label{sec:exp_estimators}

\noindent\textbf{Evaluation protocol.}
We compare RoboPRM trained on the LIBERO dataset with eight existing progress models.
GVL~\cite{gvl}, TOPReward~\cite{topreward}, VLAC~\cite{vlac}, and RoboReward~\cite{lee2026roboreward} are zero-shot on LIBERO, whereas Robometer~\cite{liang2026robometer}, and Robo-Dopamine~\cite{robodopamine} include LIBERO in their training set.
We use the ReWiND checkpoint retrained by the Robometer authors, and follow the recipe of Robot Critics~\cite{robotcritics} to train a checkpoint on LIBERO data.
We measure the global property (\cref{eq:global}) with the value-order correlation (VOC)~\cite{gvl} and the local property (\cref{eq:local}) with the pairwise accuracy on preference pairs (\cref{eq:pref_pairs}).
To avoid leakage from the training data, VOC is computed on 189 successful episodes of $\pi_{0.5}$ on LIBERO-Long, and pairwise accuracy on 8,031 pairs of counterfactual rollouts constructed from demonstrations held out from our training.
VOC uses the progress score predicted by each model.
For pairwise accuracy, every model scores each rollout independently, and a pair from the same group counts as correct when the rollout preferred by the ground-truth label receives the higher score.
Robot Critics instead compares two frames directly, so we apply it to the last frames of the two rollouts and derive its VOC from its comparisons among the frames of an episode.
While Robometer also provides a preference head for two video inputs, it reaches a lower pairwise accuracy of 0.736 than the 0.750 of the progress output. We therefore use the progress output for both local ranking and test-time steering, following the original paper's test-time selection experiment settings.

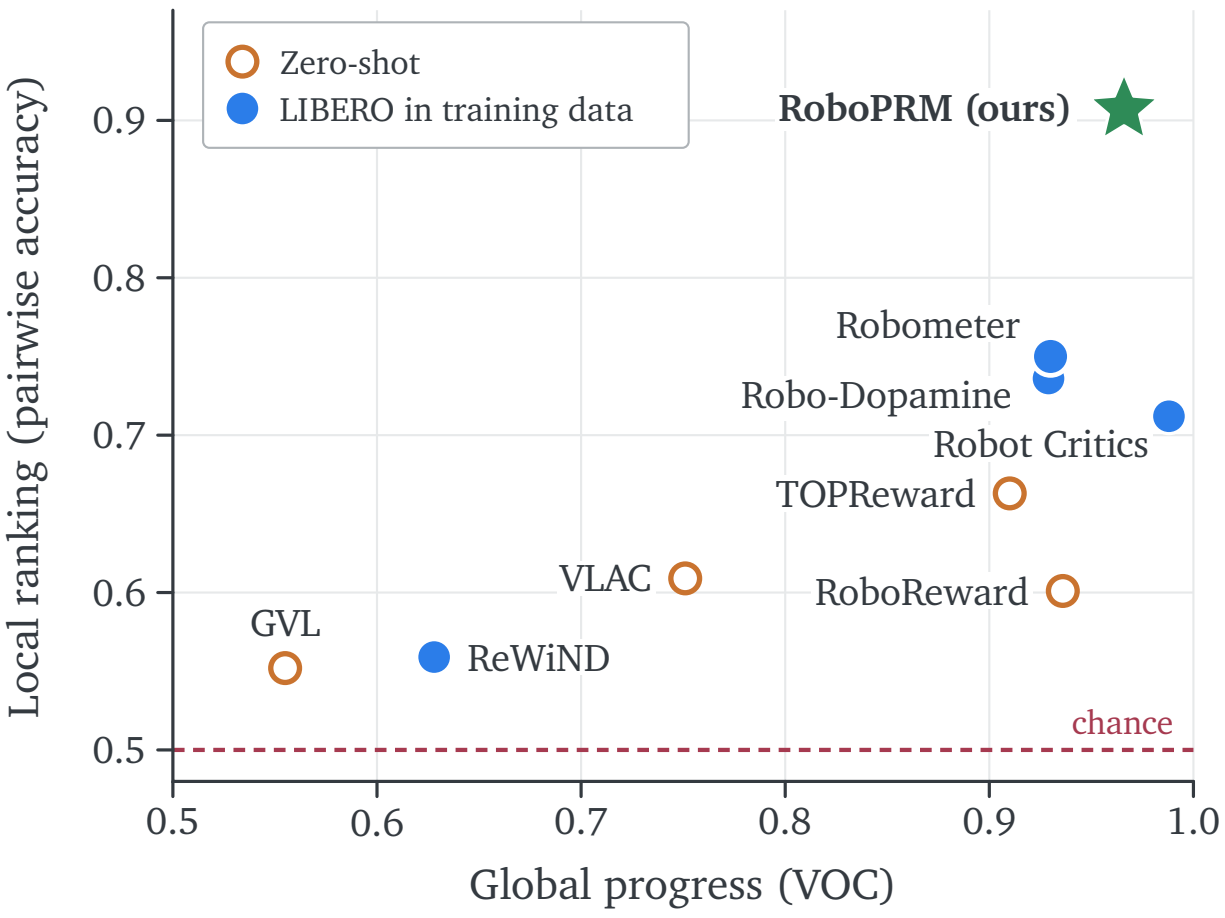
\begin{figure}[t]
  \centering
  \definecolor{dcink}{HTML}{343A40}
  \definecolor{dcmuted}{HTML}{6C757D}
  \definecolor{candc}{HTML}{2B7DE9}
  \definecolor{zsc}{HTML}{C9732F}
  \definecolor{chancec}{HTML}{A63A50}
  \def\pmw{6.75} \def\pmh{5.1}
  \setbox0=\hbox{\scriptsize LIBERO in training data}\edef\lgw{\the\wd0}
  \begin{tikzpicture}[font=\footnotesize, text=dcink,
      zs/.style={circle, draw=zsc, fill=white, line width=1.0pt, inner sep=0pt, minimum size=1.9mm},
      tr/.style={circle, draw=white, fill=candc, line width=0.6pt, inner sep=0pt, minimum size=2.3mm},
      tro/.style={tr, line width=0.9pt, minimum size=2.5mm},
      star/.pic={\path[draw=white, fill=gaingreen, line width=0.6pt, line join=round]
        (90:2.4mm) -- (126:1.08mm) -- (162:2.4mm) -- (198:1.08mm) -- (234:2.4mm) -- (270:1.08mm) -- (306:2.4mm)
        -- (342:1.08mm) -- (18:2.4mm) -- (54:1.08mm) -- cycle;},
      axis/.style={draw=dcink, line width=0.6pt, line cap=round},
      grid/.style={draw=dcmuted!16, line width=0.4pt},
      lab/.style={inner sep=0.7pt, fill=white}]
    \begin{scope}[x=\pmw cm/0.5, y=\pmh cm/0.49, shift={(-0.5, -0.48)}]
      \foreach \t in {0.6, 0.7, 0.8, 0.9, 1.0} {\draw[grid] (\t, 0.48) -- (\t, 0.97);}
      \foreach \t in {0.6, 0.7, 0.8, 0.9} {\draw[grid] (0.5, \t) -- (1.0, \t);}
      \draw[draw=chancec, line width=0.8pt, dash pattern=on 2.2pt off 1.6pt] (0.5, 0.5) -- (1.0, 0.5);
      \node[font=\scriptsize, text=chancec, anchor=south east, inner sep=0.7pt, fill=white] at ([xshift=-1.0mm, yshift=0.7mm]1.0, 0.5) {chance};
      \draw[axis] (0.5, 0.97) -- (0.5, 0.48) -- (1.0, 0.48);
      \foreach \t in {0.5, 0.6, 0.7, 0.8, 0.9, 1.0} {
        \draw[axis] (\t, 0.48) -- ++(0, -1mm);
        \node[anchor=north, inner sep=0pt] at ([yshift=-1.7mm]\t, 0.48) {\t};
      }
      \foreach \t in {0.5, 0.6, 0.7, 0.8, 0.9} {
        \draw[axis] (0.5, \t) -- ++(-1mm, 0);
        \node[anchor=east, inner sep=0pt] at ([xshift=-1.7mm]0.5, \t) {\t};
      }
      \node[font=\small, anchor=north, inner sep=0pt] at ([yshift=-5.6mm]0.75, 0.48) {Global progress (VOC)};
      \node[font=\small, anchor=south, inner sep=0pt, rotate=90] at ([xshift=-8.2mm]0.5, 0.725) {Local ranking (pairwise accuracy)};
      \coordinate (gvl) at (0.555, 0.552);
      \coordinate (vlac) at (0.751, 0.609);
      \coordinate (topr) at (0.910, 0.663);
      \coordinate (rrew) at (0.936, 0.601);
      \coordinate (rewind) at (0.628, 0.559);
      \coordinate (rdop) at (0.929, 0.736);
      \coordinate (rbm) at (0.930, 0.750);
      \coordinate (rcrit) at (0.988, 0.712);
      \coordinate (lprm) at (0.966, 0.907);
      \node[lab, anchor=south, yshift=1.8mm] at (gvl) {GVL};
      \node[lab, anchor=east, xshift=-1.9mm] at (vlac) {VLAC};
      \node[lab, anchor=east, xshift=-1.9mm] at (topr) {TOPReward};
      \node[lab, anchor=east, xshift=-1.9mm] at (rrew) {RoboReward};
      \node[lab, anchor=west, xshift=1.9mm] at (rewind) {ReWiND};
      \node[lab, anchor=south east, xshift=-1.7mm, yshift=0.9mm] at (rbm) {Robometer};
      \node[lab, anchor=east, xshift=-2.1mm, yshift=-1.3mm] at (rdop) {Robo-Dopamine};
      \node[lab, anchor=north east, xshift=-1.0mm, yshift=-0.5mm] at (rcrit) {Robot Critics};
      \node[lab, font=\footnotesize\bfseries, anchor=east, xshift=-3.1mm] at (lprm) {RoboPRM (ours)};
      \foreach \m in {gvl, vlac, topr, rrew} {\node[zs] at (\m) {};}
      \node[tr] at (rewind) {};
      \node[tr] at (rcrit) {};
      \node[tr] at (rdop) {};
      \node[tro] at (rbm) {};
      \pic at (lprm) {star};
      \coordinate (lg) at ([xshift=2.0mm, yshift=-0.8mm]0.5, 0.97); %
      \draw[draw=dcmuted!55, fill=white, line width=0.4pt, rounded corners=1.2pt]
        (lg) rectangle ([xshift=5.0mm+\lgw+1.4mm, yshift=-8.3mm]lg);
      \node[zs] at ([xshift=2.6mm, yshift=-2.6mm]lg) {};
      \node[tr] at ([xshift=2.6mm, yshift=-5.7mm]lg) {};
      \node[font=\scriptsize, inner sep=0pt, anchor=base west] at ([xshift=5.0mm, yshift=-3.4mm]lg) {Zero-shot};
      \node[font=\scriptsize, inner sep=0pt, anchor=base west] at ([xshift=5.0mm, yshift=-6.5mm]lg) {LIBERO in training data};
    \end{scope}
  \end{tikzpicture}
  \caption{\textbf{Global progress against local ranking on LIBERO data.}
  Each point is a progress model.}
  \label{fig:pm_eval}
\end{figure}

\noindent\textbf{Global progress vs.\ local ranking.}
Accurate global progress estimation does not imply accurate local ranking.
As shown in \cref{fig:pm_eval}, RoboReward and Robometer reach nearly the same VOC, yet they diverge in local pairwise ranking accuracy (0.601 vs.\ 0.750), and a similar spread appears among all existing models with a high VOC.
Even the models whose training data include LIBERO remain far from reliable local ranking, showing that in-domain data alone does not close this gap.
Our RoboPRM, in contrast, maintains a high VOC while raising local pairwise accuracy to 0.907.
These results suggest that the gap stems from how progress models are supervised rather than from their training domain: time-derived progress targets teach a model \textit{how far} a trajectory has progressed, whereas telling \textit{which way} to go next requires comparisons among local candidates that share the same history.
We next verify whether this advantage transfers from perturbation-derived pairs to candidates sampled by policies at test time.

\begin{table*}[t]
  \caption{\textbf{Closed-loop success rate on LIBERO-Long and LIBERO-Plus Long} (\%).
  \textbf{Bold} marks the best result for each policy, and the green arrows give the gain of RoboPRM over the unsteered policy.
  Sens. noise and Robot init.\ denote sensor noise and robot initial states.}
  \label{tab:closed_libero}
  \centering
  \footnotesize
  \setlength{\tabcolsep}{3pt}
  \renewcommand{\arraystretch}{1.25}
  \newcommand{\sel}[1]{\hspace{1.2em}\textit{#1}}
  \renewcommand{\tabularxcolumn}[1]{m{#1}}
  \begin{tabularx}{\textwidth}{l
      >{\hsize=0.92\hsize\centering\arraybackslash}X
      *{2}{>{\centering\arraybackslash}X}
      >{\hsize=1.16\hsize\centering\arraybackslash}X
      *{4}{>{\centering\arraybackslash}X}
      >{\hsize=0.92\hsize\centering\arraybackslash}X}
    \toprule
    \multirow{2}{*}[-4.5pt]{\textbf{Method}}
    & \multirow{2}{*}[-4.5pt]{\begin{tabular}{@{}c@{}}\textbf{LIBERO}\\\textbf{Long}\end{tabular}}
    & \multicolumn{8}{c}{\textbf{LIBERO-Plus Long}} \\
    \cmidrule(l){3-10}
    & & Camera & Light & Background & Sens. Noise & Language & Robot init.\ & Layout & Overall \\
    \midrule
    \rowcolor{baselinebg} $\pi_0$           & 86.4 & 46.5 & 82.8 & 75.2 & 71.6 & 69.4 & 47.0 & 80.9 & 66.0 \\
    \textit{Random} & 86.8 & 46.5 & 85.0 & 73.0 & 71.9 & 68.9 & 46.1 & 81.4 & 65.9 \\
    \textit{+ Robometer} & 89.0 & 48.7 & 84.3 & 74.0 & 73.1 & 70.0 & 52.7 & 84.6 & 68.1 \\
    \rowcolor{oursbg} \textit{+ Ours} & \textbf{92.8}\gain{6.4} & \textbf{53.0}\gain{6.5} & \textbf{87.5}\gain{4.7} & \textbf{84.8}\gain{9.6} & \textbf{77.7}\gain{6.1} & \textbf{78.6}\gain{9.2} & \textbf{54.8}\gain{7.8} & \textbf{87.6}\gain{6.7} & \textbf{73.2}\gain{7.2} \\
    \midrule
    \rowcolor{baselinebg} $\pi_{0.5}$       & 94.9 & 51.8 & 95.7 & 95.2 & 83.8 & 93.1 & 73.4 & 87.1 & 81.3 \\
    \textit{Random} & 93.4 & 52.7 & 96.0 & 95.5 & 83.7 & 91.9 & 74.6 & 87.5 & 81.5 \\
    \textit{+ Robometer} & 95.8 & 51.8 & \textbf{99.3} & 96.2 & 84.4 & 93.2 & 75.8 & 86.9 & 82.3 \\
    \rowcolor{oursbg} \textit{+ Ours} & \textbf{96.3}\gain{1.4} & \textbf{54.3}\gain{2.5} & 97.0\gain{1.3} & \textbf{96.5}\gain{1.3} & \textbf{85.7}\gain{1.9} & \textbf{94.3}\gain{1.2} & \textbf{76.8}\gain{3.4} & \textbf{88.2}\gain{1.1} & \textbf{83.2}\gain{1.9} \\
    \bottomrule
  \end{tabularx}
\end{table*}

\begin{table}[t]
  \caption{\textbf{Closed-loop success rate on RoboTwin~2.0} (\%). Randomized denotes the clean-to-random setting.}
  \label{tab:closed_robotwin}
  \centering
  \small
  \setlength{\tabcolsep}{4pt}
  \renewcommand{\arraystretch}{1.25}
  \newcommand{\sel}[1]{\textit{#1}}
  \renewcommand{\tabularxcolumn}[1]{m{#1}}
  \begin{tabularx}{\linewidth}{l >{\hsize=0.93\hsize\centering\arraybackslash}X >{\hsize=1.14\hsize\centering\arraybackslash}X >{\hsize=0.93\hsize\centering\arraybackslash}X}
    \toprule
    \textbf{Method} & \textbf{Clean} & \textbf{Randomized} & \textbf{Average} \\
    \midrule
    \rowcolor{baselinebg} X-VLA       & 76.2 & 27.9 & 52.0 \\
    \sel{Random} & 75.6 & 29.4 & 52.5 \\
    \sel{+ Robometer} & 76.3 & 29.7 & 53.0 \\
    \sel{+ Robometer-FT} & 76.9 & 30.5 & 53.7 \\
    \rowcolor{oursbg} \sel{+ Ours} & \textbf{77.8}\gain{1.6} & \textbf{31.4}\gain{3.5} & \textbf{54.6}\gain{2.6} \\
    \midrule
    \rowcolor{baselinebg} $\pi_{0.5}$       & 71.7 & 43.6 & 57.7 \\
    \sel{Random} & 71.5 & 44.7 & 58.1 \\
    \sel{+ Robometer} & 71.1 & 46.7 & 58.9 \\
    \sel{+ Robometer-FT} & 73.9 & \textbf{47.6} & 60.8 \\
    \rowcolor{oursbg} \sel{+ Ours} & \textbf{78.1}\gain{6.4} & 47.5\gain{3.9} & \textbf{62.8}\gain{5.1} \\
    \bottomrule
  \end{tabularx}
\end{table}

\subsection{Does better ranking improve steering?}
\label{sec:exp_closed}

\noindent\textbf{Test-time steering setup.}
At each decision step, the policy samples $K = 8$ candidate action sequences, rolls them out in the simulator from the current state, and executes the best candidate selected by the scorer (\cref{eq:select}).
Following standard benchmark protocols, policies on LIBERO predict 50 actions and execute the first 10 before replanning, whereas policies on RoboTwin~2.0 execute all predicted actions open-loop per inference step.
We compare three scorers against the unsteered policy.
\emph{Random} selects a candidate uniformly at random.
\emph{Robometer} and \emph{RoboPRM} both evaluate the same eight-frame simulated rollout for each candidate and select the highest-scoring action sequence for execution.
Finally, since the training data of Robometer includes LIBERO but not RoboTwin~2.0, we also fine-tune it on RoboTwin~2.0 demonstrations and failure trajectories using its original recipe (\emph{Robometer-FT}) for an apples-to-apples comparison with \emph{RoboPRM}. Here we use exact simulated rollouts instead of a world model to decouple candidate selection from rollout fidelity, attributing gains in task success to the scorer.

\begin{table}[t]
  \caption{\textbf{Closed-loop success rate of a world action model} (\%) on five RoboTwin~2.0 clean tasks over one seed run.
  Imagined and Simulated denote steering Motus with RoboPRM on the rollouts that Motus imagines and on rollouts executed in the simulator.}
  \label{tab:wam}
  \centering
  \small
  \setlength{\tabcolsep}{4pt}
  \renewcommand{\arraystretch}{1.25}
  \renewcommand{\tabularxcolumn}[1]{m{#1}}
  \begin{tabularx}{\linewidth}{l *{3}{>{\centering\arraybackslash}X}}
    \toprule
    \textbf{Task} & \textbf{Motus} & \textbf{Imagined} & \textbf{Simulated} \\
    \midrule
    Move can pot    & 34.0 & \textbf{42.0} & 37.0 \\
    Hanging mug     & 35.0 & 26.0 & \textbf{55.0} \\
    Place mouse pad & 59.0 & 62.0 & \textbf{68.0} \\
    Scan object     & 73.0 & 76.0 & \textbf{87.0} \\
    Handover mic    & 64.0 & 67.0 & \textbf{78.0} \\
    \midrule
    Average         & 53.0 & 54.6 & \textbf{65.0} \\
    \bottomrule
  \end{tabularx}
\end{table}

\begin{figure}[t]
  \centering
  \definecolor{simbg}{HTML}{E3EEF9} %
  \definecolor{imgbg}{HTML}{FFF3CC} %
  \definecolor{tipc}{HTML}{C00000}
  \definecolor{okc}{HTML}{343A40}
  \resizebox{\linewidth}{!}{%
  \begin{tikzpicture}[x=1cm, y=1cm, font=\scriptsize,
      frame/.style={inner sep=0, outer sep=0, anchor=north west},
      note/.style={fill=white, fill opacity=0.85, text opacity=1, inner sep=0.8pt, font=\fontsize{6}{7}\selectfont}]
    \def\fw{1.6}  \def\fh{1.2}  \def\dx{0.06}  \def\dy{0.12}  \def\fx{0.40}
    \pgfmathsetmacro{\xr}{\fx+4*\fw+3*\dx+0.06} %
    \foreach \t [count=\j from 0] in {4,8,12,16}
      \node[anchor=south] at (\fx+\j*\fw+\j*\dx+0.5*\fw, 0.03) {$t{+}\t$};
    \foreach \kind/\name/\bg [count=\r from 0] in {sim/Simulated/simbg, imag/Imagined/imgbg} {
      \pgfmathsetmacro{\ry}{-\r*(\fh+\dy)}
      \fill[\bg, rounded corners=1pt] (0, \ry+0.05) rectangle (\xr, \ry-\fh-0.05);
      \node[rotate=90, anchor=center, inner sep=0pt] at (0.20, \ry-0.5*\fh) {\name};
      \foreach \t [count=\j from 0] in {4,8,12,16}
        \node[frame] (f-\r-\j) at (\fx+\j*\fw+\j*\dx, \ry)
          {\includegraphics[width=\fw cm, height=\fh cm]{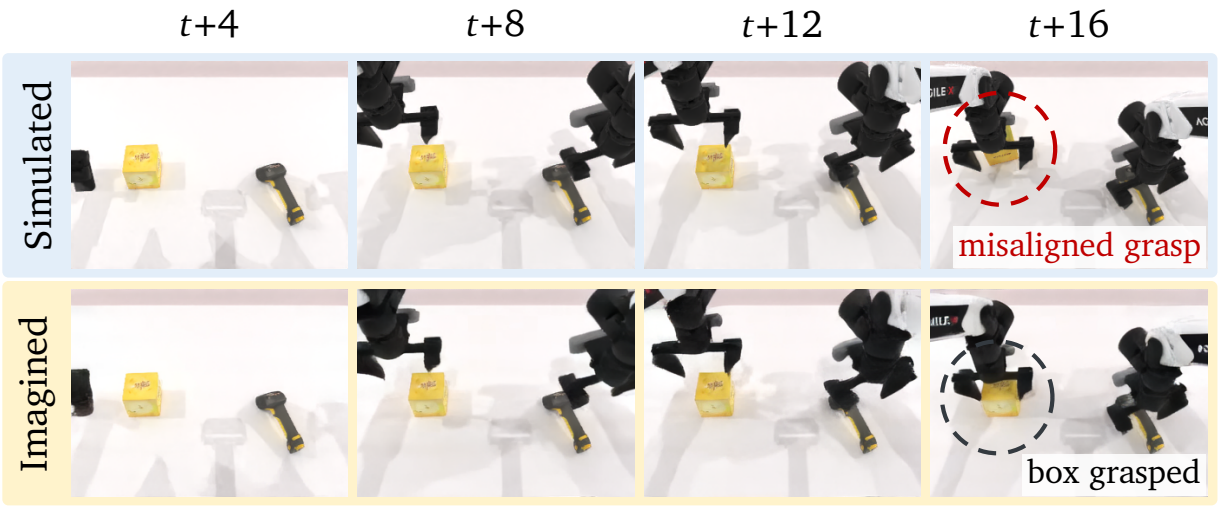}};
    }
    \draw[tipc, densely dashed, line width=0.7pt] ($(f-0-3.center)+(-0.25*\fw, 0.08*\fh)$) ellipse ({0.20*\fw} and {0.27*\fh});
    \node[note, anchor=south east, text=tipc, align=right] at (f-0-3.south east) {misaligned grasp};
    \draw[okc, densely dashed, line width=0.7pt] ($(f-1-3.center)+(-0.26*\fw, -0.02*\fh)$) ellipse ({0.20*\fw} and {0.27*\fh});
    \node[note, anchor=south east] at (f-1-3.south east) {box grasped};
  \end{tikzpicture}}
  \caption{\textbf{Simulated and imagined rollouts of the same action sequence.}
  For one candidate of Motus on the \texttt{scan\_object} task, the gripper is misaligned with the box when the actions are executed in the simulator, whereas the future imagined by Motus shows a successful grasp and is selected by RoboPRM as a result.}
  \label{fig:motus_imagination}
\end{figure}

\noindent\textbf{Steering results.}
The ranking advantage of RoboPRM carries over to test-time steering.
In the in-domain settings, RoboPRM raises $\pi_0$ from 86.4\% to 92.8\% on LIBERO-Long in \cref{tab:closed_libero} and lifts $\pi_{0.5}$ from 71.7\% to 78.1\% on RoboTwin~2.0 clean scenes in \cref{tab:closed_robotwin}.
Across both benchmarks, random selection among the $K$ candidates yields negligible change, implying that mere multi-sampling brings little benefit, whereas Robometer achieves subpar gains, consistent with its weaker local ranking performance.
These results show that test-time steering depends more on how precisely it ranks the candidates of a single decision step than on how well a scorer tracks global progress.
Notably, \textbf{(1)}~RoboPRM is effective across run-time policies, as a single RoboPRM per benchmark trained without any policy-generated rollouts steers the policies of distinct architectures and action spaces, such as $\pi_{0.5}$ with joint positions and X-VLA with end-effector poses.
\textbf{(2)}~The improvement also extends to out-of-domain regimes unseen by either the policy or RoboPRM during training.
RoboPRM lifts $\pi_0$ from 66.0\% to 73.2\% overall on the LIBERO-Plus perturbations, such as viewpoint, lighting, and background changes, and also yields consistent gains in the randomized scenes of RoboTwin~2.0.
This suggests that a scorer capable of generalizing beyond its training distribution, paired with test-time steering, can complement training data scaling, improving policies' robustness.

\noindent\textbf{World action model.}
We further test RoboPRM on Motus~\cite{bi2025motus}, a world action model that imagines the future of every action sequence it generates by itself, on five RoboTwin~2.0 tasks.
As shown in \cref{tab:wam}, steering with simulated rollouts raises its average success rate from 53.0\% to 65.0\%, whereas steering with its own imagined rollouts boosts the unsteered policy only marginally.
\Cref{fig:motus_imagination} illustrates why: for the same action sequence, the imagined rollout shows a successful grasp while in the simulator the gripper is misaligned with the box, so the imagined rollouts do not capture the subtle differences between action candidates that decide the outcome.
Making world models faithful to such action differences is therefore an important direction for extending test-time steering beyond simulators.

\subsection{Ablation and analysis}
\label{sec:exp_ablation}

\begin{table}[t]
  \caption{\textbf{Loss ablation and model variants.} Success is the closed-loop success rate (\%) of $\pi_0$ on LIBERO-Long.}
  \label{tab:ablation}
  \centering
  \footnotesize
  \setlength{\tabcolsep}{0pt}
  \renewcommand{\arraystretch}{1.15}
  \newcommand{\sel}[1]{\textit{#1}}
  \begin{tabular*}{\linewidth}{@{\extracolsep{\fill}}l ccc@{}}
    \toprule
    \textbf{Method} & \textbf{VOC} & \textbf{Pair acc.} & \textbf{Success} \\
    \midrule
    $\pi_0$ & -- & -- & 86.4 \\
    \sel{+ Ours (Q-Former) w/} $\mathcal{L}_{\text{progress}}$ & \textbf{0.974} & 0.724 & 89.6 \\
    \sel{+ Ours (Q-Former) w/} $\mathcal{L}_{\text{rank}}$ & -- & 0.886 & 91.2 \\
    \sel{+ Ours (Q-Former) Full} & 0.966 & \textbf{0.907} & \textbf{92.8} \\
    \sel{+ Ours (VLM) Full} & 0.969 & 0.900 & 92.2 \\
    \bottomrule
  \end{tabular*}
\end{table}

\noindent\textbf{Loss ablation and model variants.}
\Cref{tab:ablation} examines which part of the supervision drives the gain.
Trained with the progress loss alone, RoboPRM has no ranking score and instead selects the candidate whose rollout ends with the highest predicted progress.
This variant attains the highest VOC yet the lowest local ranking accuracy and the smallest closed-loop gain, showing that progress supervision by itself is insufficient for selecting better candidates at test time.
The ranking loss alone restores local ranking and brings a larger gain, and combining it with progress prediction as an anchor achieves the best result, raising $\pi_0$ from 86.4\% to 92.8\% on LIBERO-Long.
Moreover, the VLM variant performs on par with the Q-Former variant both offline and in closed loop, indicating that our data construction and learning objectives apply across model architectures.

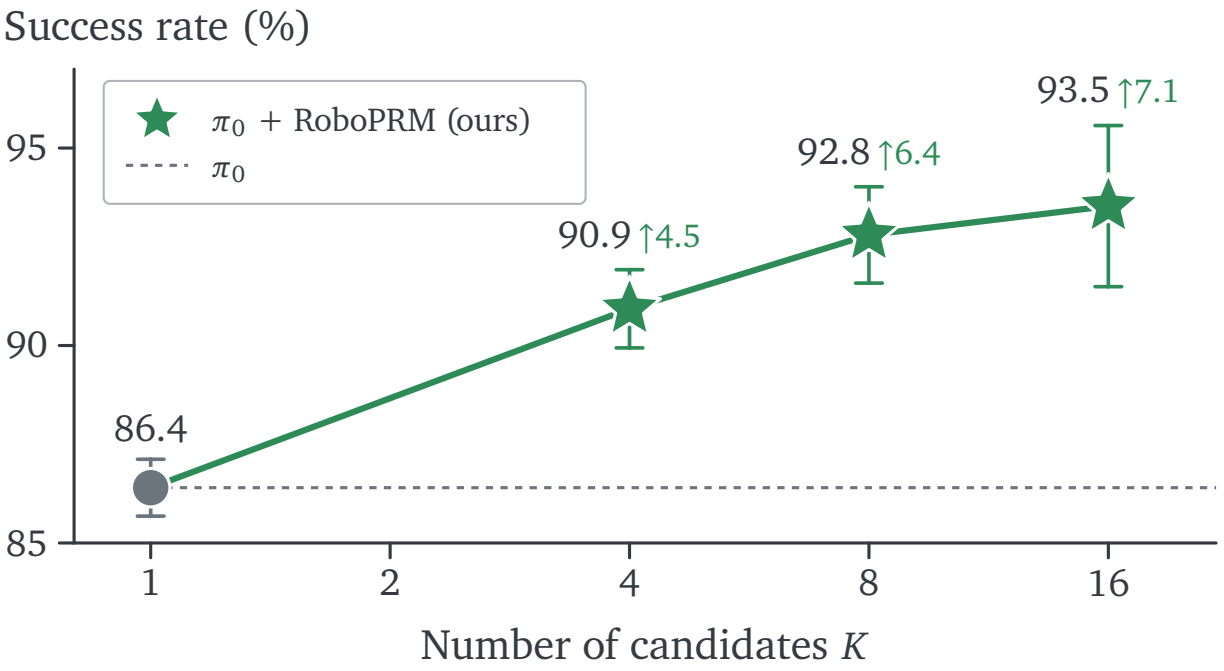
\begin{figure}[t]
  \centering
  \definecolor{dcink}{HTML}{343A40}
  \definecolor{dcmuted}{HTML}{6C757D}
  \def\figw{8.195} \def\skh{3.2}
  \setbox0=\hbox{\footnotesize 95}\edef\tkw{\the\wd0}
  \pgfmathsetmacro{\gl}{(\tkw+1.7mm)/1cm}
  \pgfmathsetmacro{\skw}{\figw-\gl}
  \setbox0=\hbox{\scriptsize $\pi_0$ + RoboPRM (ours)}\edef\lgw{\the\wd0}
  \def\skgain#1{\,{\scriptsize\color{gaingreen}$\uparrow$#1}}
  \begin{tikzpicture}[font=\footnotesize, text=dcink,
      base/.style={circle, draw=white, fill=dcmuted, line width=0.6pt, inner sep=0pt, minimum size=2.6mm},
      star/.pic={\path[draw=white, fill=gaingreen, line width=0.6pt, line join=round]
        (90:2.2mm) -- (126:0.99mm) -- (162:2.2mm) -- (198:0.99mm) -- (234:2.2mm) -- (270:0.99mm) -- (306:2.2mm)
        -- (342:0.99mm) -- (18:2.2mm) -- (54:0.99mm) -- cycle;},
      axis/.style={draw=dcink, line width=0.6pt, line cap=round},
      dashedbase/.style={draw=dcmuted, line width=0.6pt, dash pattern=on 1.4pt off 1.4pt},
      lab/.style={inner sep=1pt, fill=white}]
    \begin{scope}[x=\skw cm/4.77, y=\skh cm/12, shift={(0.32, -85)}]
      \draw[dashedbase] (0, 86.4) -- (4.45, 86.4);
      \draw[axis] (-0.32, 97) -- (-0.32, 85) -- (4.45, 85);
      \foreach \x/\k in {0/1, 1/2, 2/4, 3/8, 4/16} {
        \draw[axis] (\x, 85) -- ++(0, -1mm);
        \node[anchor=north, inner sep=0pt] at ([yshift=-1.7mm]\x, 85) {\k};
      }
      \foreach \t in {85, 90, 95} {
        \draw[axis] (-0.32, \t) -- ++(-1mm, 0);
        \node[anchor=east, inner sep=0pt] at ([xshift=-1.7mm]-0.32, \t) {\t};
      }
      \node[font=\small, anchor=north, inner sep=0pt] at ([yshift=-5.6mm]2.065, 85) {Number of candidates $K$};
      \node[font=\small, anchor=south west, inner sep=0pt] at ([xshift=-\gl cm, yshift=1.5mm]-0.32, 97) {Success rate (\%)};
      \draw[draw=gaingreen, line width=1.2pt, line join=round, line cap=round]
        (0, 86.4) -- (2, 90.93) -- (3, 92.80) -- (4, 93.53);
      \foreach \x/\m/\s/\c in {0/86.40/0.72/dcmuted, 2/90.93/0.99/gaingreen, 3/92.80/1.22/gaingreen, 4/93.53/2.04/gaingreen} {
        \draw[draw=\c, line width=0.7pt, line cap=round] (\x, \m-\s) -- (\x, \m+\s)
          ([xshift=-0.9mm]\x, \m-\s) -- ([xshift=0.9mm]\x, \m-\s) ([xshift=-0.9mm]\x, \m+\s) -- ([xshift=0.9mm]\x, \m+\s);
      }
      \node[lab, anchor=south] at ([yshift=0.7mm]0, 87.12) {86.4};
      \node[lab, anchor=south] at ([yshift=0.7mm]2, 91.92) {90.9\skgain{4.5}};
      \node[lab, anchor=south] at ([yshift=0.7mm]3, 94.02) {92.8\skgain{6.4}};
      \node[lab, anchor=south] at ([yshift=0.7mm]4, 95.57) {93.5\skgain{7.1}};
      \node[base] at (0, 86.4) {};
      \foreach \x/\m in {2/90.93, 3/92.80, 4/93.53} {\pic at (\x, \m) {star};}
      \coordinate (lg) at ([xshift=2.0mm, yshift=-0.8mm]-0.32, 97); %
      \draw[draw=dcmuted!55, fill=white, line width=0.4pt, rounded corners=1.2pt]
        (lg) rectangle ([xshift=7.2mm+\lgw+1.4mm, yshift=-8.3mm]lg);
      \pic[scale=0.8] at ([xshift=3.6mm, yshift=-2.6mm]lg) {star};
      \draw[dashedbase] ([xshift=1.5mm, yshift=-5.7mm]lg) -- ([xshift=5.7mm, yshift=-5.7mm]lg);
      \node[font=\scriptsize, inner sep=0pt, anchor=base west] at ([xshift=7.2mm, yshift=-3.4mm]lg) {$\pi_0$ + RoboPRM (ours)};
      \node[font=\scriptsize, inner sep=0pt, anchor=base west] at ([xshift=7.2mm, yshift=-6.5mm]lg) {$\pi_0$};
    \end{scope}
    \path (-\gl, 0) -- (\figw-\gl, 0);
  \end{tikzpicture}
  \caption{\textbf{Test-time scaling with the number of candidates.}
  Error bars show the standard deviation over three seeds.}
  \label{fig:bestofk}
\end{figure}

\noindent\textbf{Number of candidates.}
\Cref{fig:bestofk} shows the scaling behavior with respect to the number of candidates $K$.
Consistent with prior findings on test-time scaling~\cite{robomonkey,monkeys}, more samples steadily raises the success rate of $\pi_0$ on LIBERO-Long from 86.4\% without steering to 93.5\% at $K = 16$, as a larger sample pool is more likely to contain high-quality rollouts.
However, performance gradually plateaus at larger $K$ while variance across random seeds increases.
A plausible explanation~\cite{robomonkey} is that a larger candidate pool also introduces more suboptimal rollouts, increasing the likelihood that an imperfect scorer overrates a flawed action and partly offsets the benefit of sampling more good candidates.\looseness=-1

\begin{figure}[t]
  \centering
  \definecolor{dcink}{HTML}{343A40}
  \definecolor{dcmuted}{HTML}{6C757D}
  \definecolor{dcfail}{HTML}{B5615A}
  \definecolor{sqok}{HTML}{14C866}
  \definecolor{sqbad}{HTML}{FF3B30}
  \begin{tikzpicture}[x=1cm, y=1cm, font=\footnotesize, text=dcink,
      hdr/.style={anchor=south, inner sep=0pt},
      note/.style={fill=white, inner sep=1pt, font=\fontsize{6.5}{7.5}\selectfont},
      sqmark/.style={line width=1.2pt, dash pattern=on 2.6pt off 1.6pt, rounded corners=1.5pt},
      ok/.pic={\fill[white] (0,0) circle (0.195); \fill[gaingreen] (0,0) circle (0.16);
        \draw[white, line width=0.95pt, line cap=round, line join=round] (-0.077,0.0) -- (-0.021,-0.063) -- (0.085,0.07);},
      bad/.pic={\fill[white] (0,0) circle (0.195); \fill[dcfail] (0,0) circle (0.16);
        \draw[white, line width=0.95pt, line cap=round] (-0.063,-0.063) -- (0.063,0.063) (-0.063,0.063) -- (0.063,-0.063);}]
    \def\fw{2.03}  \def\fh{1.5225}  \def\dx{0.035}  \def\rg{0.09}
    \pgfmathsetmacro{\ya}{0} %
    \pgfmathsetmacro{\yb}{-\fh-\rg} %
    \def\frm#1#2#3{%
      \begin{scope}
        \clip[rounded corners=1.5pt] (#1, #2) rectangle ++(\fw, -\fh);
        \node[inner sep=0pt, anchor=north west] at (#1, #2)
          {\includegraphics[width=\fw cm, height=\fh cm]{figs/5_experiments/robochallenge_ranking/#3}};
      \end{scope}
      \draw[dcmuted!60, line width=0.3pt, rounded corners=1.5pt] (#1, #2) rectangle ++(\fw, -\fh);}
    \def\sq#1#2#3#4#5{%
      \draw[sqmark, #5] (\xl+#2/400*\fw-#4/400*\fw, #1-#3/300*\fh+#4/400*\fw) rectangle ++(2*#4/400*\fw, -2*#4/400*\fw);}

    \foreach \j/\lab in {0/0.5, 1/1.0, 2/1.5, 3/2.0} {
      \pgfmathsetmacro{\xf}{\j*(\fw+\dx)}
      \node[hdr] at (\xf+0.5*\fw, \ya+0.07) {$t{+}\lab$\,s};
      \frm{\xf}{\ya}{success_t\j.png}
      \frm{\xf}{\yb}{failure_t\j.png}
    }
    \pgfmathsetmacro{\xl}{3*(\fw+\dx)} %
    \pic[scale=0.8] at (\xl+\fw-0.2, \ya-0.2) {ok};
    \pic[scale=0.8] at (\xl+\fw-0.2, \yb-0.2) {bad};
    \sq{\ya}{215}{163}{80}{sqok}
    \sq{\yb}{227}{201}{74}{sqbad}
    \node[note, anchor=north west, text=gaingreen] at (\xl+0.06, \ya-0.06) {lifted};
    \node[note, anchor=north west, text=dcfail] at (\xl+0.06, \yb-0.06) {not lifted};
    \pgfmathsetmacro{\ly}{\yb-\fh-0.30}
    \pgfmathsetmacro{\lx}{0.5*(4*\fw+3*\dx)}
    \pic[scale=0.78] at (\lx-3.52, \ly) {ok};
    \node[anchor=west, inner sep=0pt, text height=1.5ex, text depth=0.5ex] at (\lx-3.33, \ly) {scored higher by RoboPRM};
    \pic[scale=0.78] at (\lx+0.42, \ly) {bad};
    \node[anchor=west, inner sep=0pt, text height=1.5ex, text depth=0.5ex] at (\lx+0.61, \ly) {scored lower by RoboPRM};
  \end{tikzpicture}
  \caption{\textbf{Rollouts on a real robot.}
  Two rollouts of a bowl-stacking task from the same scene around the first grasp.
  The top rollout completes the task, and the bottom one fails in the end.}
  \label{fig:robochallenge_ranking}
\end{figure}
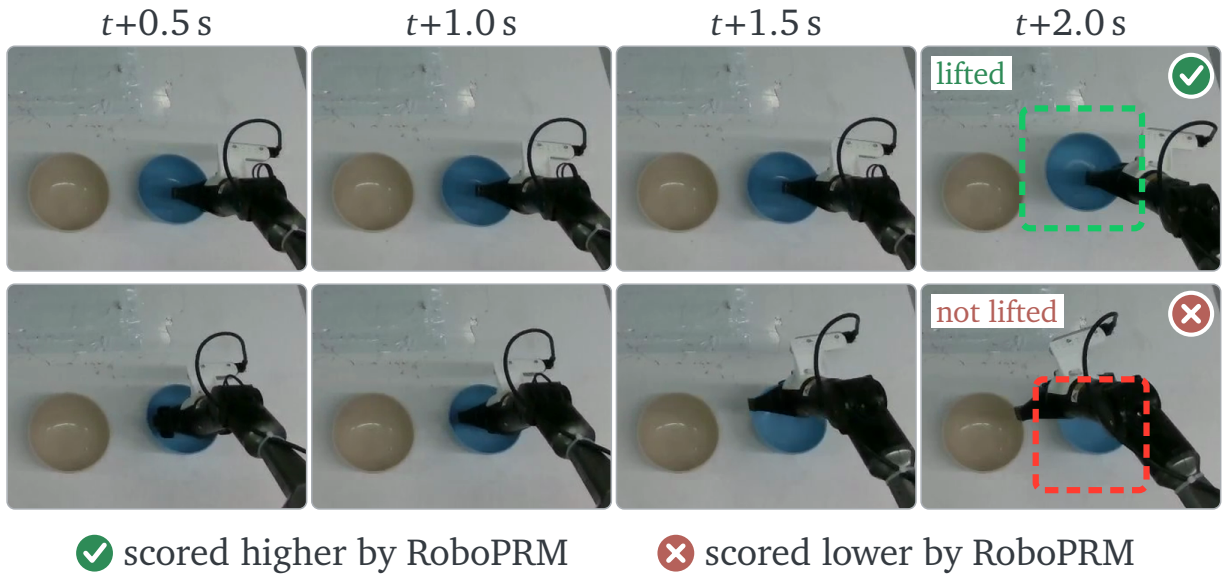

\noindent\textbf{Evaluation on real robot videos.}
Finally, we test whether RoboPRM trained purely in simulation transfers to real-robot videos, using public rollouts of the RoboChallenge~\cite{robochallenge} \texttt{stack\_bowls} task recorded on the same bimanual platform as RoboTwin~2.0.
\Cref{fig:robochallenge_ranking} shows an example in which a gripper closes and rises without the bowl, a subtle failure that RoboPRM scores below the successful rollout from the same scene.
Over 293 such pairs of successful and failed rollouts, the VLM variant fine-tuned only on RoboTwin~2.0 data prefers the successful rollout in 70\% of the comparisons within a 2.0\,s window, compared with 58\% for the same VLM zero-shot before fine-tuning, read out as in TOPReward~\cite{topreward}.
This result suggests that the counterfactual supervision learned in simulation carries over to real observations.

\section{Conclusion}
\label{sec:conclusion}
We identify a granularity mismatch in test-time steering: progress models learn \emph{how far} a task has advanced, whereas choosing among candidates requires knowing \emph{which way} to go next. RoboPRM addresses it by constructing counterfactual rollouts from demonstrations and adding preference ranking on them to progress regression. It improves closed-loop success across policies and benchmarks under in-domain and out-of-domain settings, extends to a world action model, and transfers from simulation to real videos, a promising step toward real-robot deployment.


\bibliography{main,suppl}

\clearpage

\appendix
\renewcommand{\thesection}{\Alph{section}}

\section{Benchmarks and policies}
\label{sec:supp_bench}

\begin{figure*}[t]
  \centering
  \definecolor{fwnavy}{HTML}{34447A} %
  \definecolor{fwtext}{HTML}{3F4347}
  \definecolor{fwmuted}{HTML}{5E636B}
  \def\fw{2.75} \def\ha{2.75} \def\hb{1.8305}
  \def\ga{0.15} \def\gw{0.12} \def\gg{0.195}
  \def\bp{0.06} \def\bt{0.42}
  \def\ya{3.49} \def\yb{0}
  \def\bfrm#1#2#3#4{%
    \begin{scope}
      \clip[rounded corners=1.5pt] ({#1}, {#2}) rectangle ++(\fw, #3);
      \node[inner sep=0pt, anchor=south west] at ({#1}, {#2})
        {\includegraphics[width=\fw cm, height=#3 cm]{figs/X_suppl/benchmarks/#4}};
    \end{scope}
    \draw[fwmuted, line width=0.3pt, rounded corners=1.5pt] ({#1}, {#2}) rectangle ++(\fw, #3);}
  \def\band#1#2#3#4#5{\fill[#1] ({#2}, {#4-\bp}) rectangle ({#3}, {#4+#5+\bt});}
  \begin{tikzpicture}[x=1cm, y=1cm, font=\footnotesize, text=fwtext,
      ttl/.style={font=\normalsize, text=fwnavy, inner sep=0pt, anchor=base west},
      note/.style={font=\footnotesize, text=fwmuted, anchor=base, inner sep=0pt},
      lab/.style={font=\footnotesize, text=fwtext, anchor=base, inner sep=0pt},
      swatch/.style={rounded corners=1pt, minimum width=0.34cm, minimum height=0.2cm, inner sep=0pt,
        draw=fwmuted!45, line width=0.3pt}]
    \node[ttl] at (-\bp, \ya+\ha+\bt+0.2) {(a) A LIBERO-Long task and its LIBERO-Plus variants};
    \node[note, anchor=base east] (lo) at ({6*\fw+5*\ga+\bp}, \ya+\ha+\bt+0.2) {out-of-domain};
    \node[swatch, fill=outdomainbg, anchor=east] at ([xshift=-0.09cm, yshift=0.09cm]lo.base west) {};
    \node[note, anchor=base east] (li) at ([xshift=-0.75cm]lo.base west) {in-domain};
    \node[swatch, fill=indomainbg, anchor=east] at ([xshift=-0.09cm, yshift=0.09cm]li.base west) {};
    \begin{scope}
      \clip[rounded corners=2.5pt] (-\bp, \ya-\bp) rectangle ({6*\fw+5*\ga+\bp}, \ya+\ha+\bt);
      \band{indomainbg}{-\bp}{\fw+0.5*\ga}{\ya}{\ha}
      \band{outdomainbg}{\fw+0.5*\ga}{6*\fw+5*\ga+\bp}{\ya}{\ha}
    \end{scope}
    \foreach \file/\name [count=\i from 0] in {lp_original/Original, lp_camera/Camera, lp_light/Light,
        lp_background/Background, lp_noise/Sensor noise, lp_layout/Layout} {
      \pgfmathsetmacro{\x}{\i*(\fw+\ga)}
      \bfrm{\x}{\ya}{\ha}{\file.png}
      \node[lab] at (\x+0.5*\fw, \ya+\ha+0.14) {\name};
    }
    \node[lab] at ({0.5*(6*\fw+5*\ga)}, \ya-\bp-0.34)
      {Task: \texttt{put the white mug on the left plate and put the yellow and white mug on the right plate}};
    \node[ttl] at (-\bp, \yb+\hb+\bt+0.2) {(b) RoboTwin~2.0 tasks in clean and randomized scenes};
    \foreach \task/\name [count=\i from 0] in {adjust_bottle/adjust bottle, lift_pot/lift pot,
        place_empty_cup/place empty cup} {
      \pgfmathsetmacro{\x}{\i*(2*\fw+\gw+\gg)}
      \begin{scope}
        \clip[rounded corners=2.5pt] (\x-\bp, \yb-\bp) rectangle (\x+2*\fw+\gw+\bp, \yb+\hb+\bt);
        \band{indomainbg}{\x-\bp}{\x+\fw+0.5*\gw}{\yb}{\hb}
        \band{outdomainbg}{\x+\fw+0.5*\gw}{\x+2*\fw+\gw+\bp}{\yb}{\hb}
      \end{scope}
      \bfrm{\x}{\yb}{\hb}{rt_\task_clean.png}
      \bfrm{\x+\fw+\gw}{\yb}{\hb}{rt_\task_rand.png}
      \node[lab] at (\x+0.5*\fw, \yb+\hb+0.14) {Clean};
      \node[lab] at (\x+1.5*\fw+\gw, \yb+\hb+0.14) {Randomized};
      \node[lab] at (\x+\fw+0.5*\gw, \yb-\bp-0.34) {Task: \texttt{\name}};
    }
  \end{tikzpicture}
  \caption{\textbf{Example scenes of the benchmarks.}
  (a) A LIBERO-Long task and its LIBERO-Plus variants along five of the seven perturbation dimensions.
  The other two dimensions rewrite the language instruction and change the initial state of the robot.
  (b) RoboTwin~2.0 tasks in clean and randomized scenes.}
  \label{fig:benchmarks}
\end{figure*}
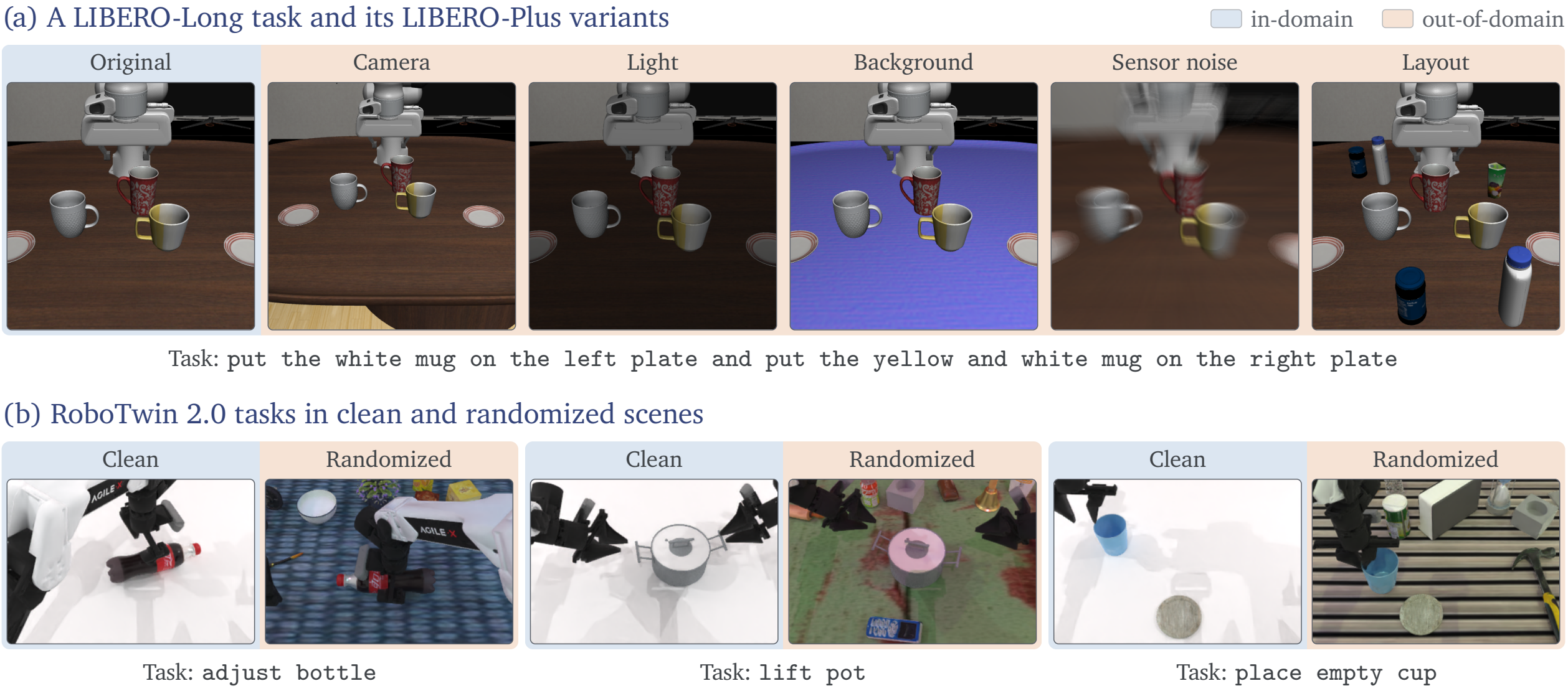

\subsection{Benchmarks}
\label{sec:supp_benchmarks}

\paragraph{LIBERO-Long and LIBERO-Plus Long.}
LIBERO-Long~\cite{libero} consists of 10 long-horizon tasks that a single-arm Franka Panda robot performs in MuJoCo.
Each observation provides a third-person image, a wrist image, and the proprioceptive state; RoboPRM reads the third-person image only.
LIBERO-Plus Long~\cite{liberoplus} perturbs the same 10 tasks along seven dimensions and contains 2,519 variants.
Each variant belongs to one dimension: camera viewpoints (419), robot initial states (393), language instructions (383), light conditions (274), background textures (289), sensor noise (449), or object layouts (312).
\Cref{fig:benchmarks}a shows one task with variants from five of the dimensions.
The training data of the policies and of RoboPRM come from the original LIBERO tasks and include none of these variants.
As in prior work~\cite{chen2026faster, yan2026flexpi}, we exclude the perturbation identifiers that the released LIBERO-Plus evaluation code appends to each instruction.

\paragraph{RoboTwin~2.0.}
RoboTwin~2.0~\cite{robotwin2} consists of 50 bimanual tasks that an Aloha-AgileX dual-arm robot performs in SAPIEN.
Each observation provides a head-camera image, two wrist images, and the proprioceptive state; RoboPRM reads the head-camera image only.
Clean scenes follow the official clean configuration: the table holds only the task objects, and the background and the lighting are fixed.
Randomized scenes follow the official randomized configuration:
the background texture, the lighting, and the table height vary, and distractor objects are placed on the table (\cref{fig:benchmarks}b).
Following the official protocol, instructions are sampled from the templates of the training data in the clean setting and from held-out templates in the randomized setting.
In the clean-to-random setting, the policies and RoboPRM are trained on data from clean scenes only and are tested in randomized scenes.

\subsection{Policies}
\label{sec:supp_policies}

All policies are used as released, without fine-tuning.
\Cref{tab:steer_settings} lists the lookahead horizon and the number of executed actions for each policy.
On LIBERO, we use the $\pi_0$~\cite{black2024pi0} checkpoint released with openpi and the $\pi_{0.5}$~\cite{pi05} checkpoint released with LeRobot.
On RoboTwin~2.0, we use the multi-task $\pi_{0.5}$ checkpoint released by the RoboTwin~2.0 authors.
It is trained on the clean demonstrations of the 50 tasks and outputs 14-dimensional joint actions.
For X-VLA~\cite{xvla}, we use the RoboTwin~2.0 checkpoint released by its authors, which is trained on clean demonstrations only.
It outputs end-effector poses, which we execute following its released evaluation code.
For Motus~\cite{bi2025motus}, we use the RoboTwin~2.0 checkpoint released by its authors, which is trained on demonstrations from both clean and randomized scenes.
In each inference call, Motus jointly generates 16 actions and the corresponding future video frames.
We test Motus in clean scenes on five tasks: \texttt{move\_can\_pot}, \texttt{hanging\_mug}, \texttt{place\_mouse\_pad}, \texttt{scan\_object}, and \texttt{handover\_mic}.

\section{Model details}
\label{sec:supp_model}

\subsection{Q-Former variant}

\begin{figure}[t]
  \centering
  \definecolor{dcink}{HTML}{343A40}
  \definecolor{dcmuted}{HTML}{6C757D}
  \definecolor{arline}{HTML}{8A939C} %
  \definecolor{arhist}{HTML}{5F86B5} %
  \definecolor{arroll}{HTML}{C2736A} %
  \definecolor{arfrozen}{HTML}{DDE7F3} %
  \definecolor{arfrozenedge}{HTML}{8FA6C4}
  \definecolor{arpanel}{HTML}{FBF8EE} %
  \definecolor{arpaneledge}{HTML}{D9CFAF}
  \definecolor{arsa}{HTML}{F7DEC9} %
  \definecolor{arsaedge}{HTML}{DDA982}
  \definecolor{arca}{HTML}{E7EAEE} %
  \definecolor{arcaedge}{HTML}{A9B1BA}
  \definecolor{arff}{HTML}{E7DDF1} %
  \definecolor{arffedge}{HTML}{B5A1CF}
  \definecolor{arfft}{HTML}{DDEBD5} %
  \definecolor{arfftedge}{HTML}{9BBE8B}
  \definecolor{armlp}{HTML}{F6EFD6} %
  \definecolor{armlpedge}{HTML}{CDBE8E}
  \definecolor{tokg}{HTML}{CFE3C3} \definecolor{tokgedge}{HTML}{8FB57B}
  \definecolor{tokb}{HTML}{CFDCEF} \definecolor{tokbedge}{HTML}{8FA6C4}
  \definecolor{toks}{HTML}{F6D2C6} \definecolor{toksedge}{HTML}{D99A85}
  \definecolor{toky}{HTML}{F8E7B0} \definecolor{tokyedge}{HTML}{D4B95E}
  \def\fs{0.82}
  \def\afrm#1#2#3{%
    \begin{scope}
      \clip[rounded corners=1.5pt] (#1, #2) rectangle ++(\fs, \fs);
      \node[inner sep=0pt, anchor=south west] at (#1, #2) {\includegraphics[width=\fs cm, height=\fs cm]{figs/4_method/arch/#3}};
    \end{scope}
    \draw[arline, line width=0.3pt, rounded corners=1.5pt] (#1, #2) rectangle ++(\fs, \fs);}
  \begin{tikzpicture}[x=1cm, y=1cm, font=\footnotesize, text=dcink,
      arr/.style={-{Stealth[length=1.3mm, width=1.1mm]}, line width=0.55pt, draw=arline},
      feat/.style={-{Stealth[length=1.4mm, width=1.2mm]}, line width=0.8pt},
      mod/.style={rounded corners=2.5pt, line width=0.5pt, align=center, inner sep=1pt},
      pill/.style={rounded corners=5pt, line width=0.5pt, draw=arline, fill=white, inner sep=1pt},
      lab/.style={font=\scriptsize},
      pics/tok/.style 2 args={code={
        \draw[draw=#2, fill=#1, line width=0.4pt, rounded corners=0.8pt] (-0.105,-0.105) rectangle (0.105,0.105);}}]
    \node[pill, rounded corners=4pt, minimum width=3.55cm, minimum height=0.66cm, align=center, font=\scriptsize]
      (ins) at (1.775, 6.05) {pick up the alphabet soup and\\place it in the basket};
    \node[mod, draw=arfrozenedge, fill=arfrozen, minimum width=2.1cm, minimum height=0.5cm]
      (tenc) at (7.15, 6.05) {{\color{arhist}\scriptsize\ding{100}}\,Text Encoder};
    \draw[arr] (ins.east) -- (tenc.west) node[lab, midway, above=-1pt] {Instruction $\ell$};
    \foreach \x/\ca/\cb in {3.675/tokg/tokb, 5.745/toks/toky} {
      \draw[pill, rounded corners=4pt] (\x-0.975, 4.8) rectangle (\x+0.975, 5.24);
      \pic at (\x-0.70, 5.02) {tok={\ca}{\ca edge}};
      \pic at (\x-0.36, 5.02) {tok={\cb}{\cb edge}};
      \foreach \d in {-0.09, 0, 0.09} {\fill[dcink] (\x+\d, 5.02) circle (0.33pt);}
      \pic at (\x+0.36, 5.02) {tok={\ca}{\ca edge}};
      \pic at (\x+0.70, 5.02) {tok={\cb}{\cb edge}};
    }
    \draw[pill, rounded corners=4pt] (6.84, 4.8) rectangle (8.1, 5.24);
    \foreach \dx in {-0.47, -0.25, 0.25, 0.47} {
      \draw[draw=arline, fill=white, line width=0.4pt, rounded corners=0.8pt] (7.47+\dx-0.085, 4.935) rectangle (7.47+\dx+0.085, 5.105);}
    \foreach \d in {-0.085, 0, 0.085} {\fill[dcink] (7.47+\d, 5.02) circle (0.33pt);}
    \node[lab] at (3.56, 5.45) {Ranking Queries $Q_r$};
    \node[lab] at (5.87, 5.45) {Progress Queries $Q_p$};
    \draw[arr] (7.47, 5.8) -- (7.47, 5.25) node[midway, right=0pt] {$W$};
    \draw[draw=arpaneledge, fill=arpanel, line width=0.5pt, rounded corners=5pt] (2.46, 1.5) rectangle (8.2, 4.5);
    \node[mod, draw=arsaedge, fill=arsa, minimum width=5.4cm, minimum height=0.5cm] (sa) at (5.4, 4.1) {Masked Self-Attention};
    \node[mod, draw=arcaedge, fill=arca, minimum width=1.95cm, minimum height=0.56cm] (ca1) at (3.675, 2.82) {Cross-Attention};
    \node[mod, draw=arcaedge, fill=arca, minimum width=1.95cm, minimum height=0.56cm] (ca2) at (5.745, 2.82) {Cross-Attention};
    \node[mod, draw=arffedge, fill=arff, minimum width=4.02cm, minimum height=0.6cm] (ff) at (4.71, 1.95) {Feed Forward};
    \node[mod, draw=arfftedge, fill=arfft, minimum width=1.26cm, minimum height=0.6cm, font=\scriptsize] (fft) at (7.47, 1.95) {Feed\\Forward};
    \node at (7.86, 3.2) {$\times N$};
    \node[mod, draw=armlpedge, fill=armlp, minimum width=1.5cm, minimum height=0.42cm] (mr) at (3.675, 1.025) {MLP};
    \node[mod, draw=armlpedge, fill=armlp, minimum width=1.5cm, minimum height=0.42cm] (mp) at (5.745, 1.025) {MLP + $\sigma$};
    \node[pill, minimum width=1.9cm, minimum height=0.5cm] (r) at (3.675, 0.3) {$R(o_{\le t}, \tau, \ell)$};
    \node[pill, minimum width=1.6cm, minimum height=0.5cm] (p) at (5.745, 0.3) {$P(o_{\le t}, \ell)$};
    \node[anchor=east] (lr) at (2.2, 0.3) {$\mathcal{L}_{\text{rank}}$};
    \node[anchor=west] (lp) at (7.02, 0.3) {$\mathcal{L}_{\text{progress}}$};
    \draw[arr] (r.west) -- (lr.east);
    \draw[arr] (p.east) -- (lp.west);
    \foreach \y/\na/\nb/\col/\name/\txt in {3.54/history_1/history_2/arhist/eh/{History $o_{\le t}$}, 1.28/rollout_1/rollout_2/arroll/er/{Rollout $\tau$}} {
      \afrm{0.1}{\y+0.1}{\na.png}
      \afrm{0}{\y}{\nb.png}
      \node[lab, anchor=south west, inner sep=0pt] at (0, \y+\fs+0.2) {\txt};
      \draw[draw=arfrozenedge, fill=arfrozen, line width=0.5pt, rounded corners=3pt]
        (1.14, \y+0.46+0.52) -- (2.08, \y+0.46+0.4) -- (2.08, \y+0.46-0.4) -- (1.14, \y+0.46-0.52) -- cycle;
      \node[align=center, font=\scriptsize, inner sep=0pt] at (1.61, \y+0.46) {{\color{arhist}\scriptsize\ding{100}}\,Video\\Encoder};
      \coordinate (\name) at (2.08, \y+0.46);
      \draw[feat, draw=\col, -{Stealth[length=1.1mm, width=1.0mm]}] (0.925, \y+0.46) -- (1.13, \y+0.46);
    }
    \draw[feat, draw=arhist, rounded corners=4pt] (eh) -- (2.27, 4.0) -- (2.27, 2.96) -- (2.69, 2.96);
    \draw[feat, draw=arroll, rounded corners=4pt] (er) -- (2.27, 1.74) -- (2.27, 2.68) -- (2.69, 2.68);
    \node[text=arhist, anchor=east, inner sep=1pt] at (2.21, 3.3) {$X_h$};
    \node[text=arroll, anchor=east, inner sep=1pt] at (2.21, 2.4) {$X_\tau$};
    \foreach \x/\m/\o in {3.675/mr/r, 5.745/mp/p} {
      \draw[arr] (\x, 4.8) -- (\x, 4.36);
      \draw[arr] (\x, 3.85) -- (\x, 3.11);
      \draw[arr] (\x, 2.54) -- (\x, 2.26);
      \draw[arr] (\x, 1.65) -- (\m.north);
      \draw[arr] (\m.south) -- (\o.north);
    }
    \draw[arr] (7.47, 4.8) -- (7.47, 4.36);
    \draw[arr] (7.47, 3.85) -- (7.47, 2.26);
    \draw[feat, draw=arhist, line join=round] (2.27, 3.55) -- (3.595, 3.55) arc[start angle=180, end angle=0, radius=0.08]
      -- (4.2, 3.55) [rounded corners=5pt] -- (5.12, 3.55) -- (5.12, 3.11);
    \fill[arhist] (2.27, 3.55) circle (1.5pt);
  \end{tikzpicture}
  \caption{\textbf{Architecture of the Q-Former variant of RoboPRM.}
  Frozen encoders map the observation history, a candidate rollout, and the instruction to tokens.
  The progress queries $Q_p$ read the history, and the ranking queries $Q_r$ read the history and the candidate rollout.
  Two MLP heads output the global progress $P$ and the local ranking score $R$.}
  \label{fig:arch}
\end{figure}
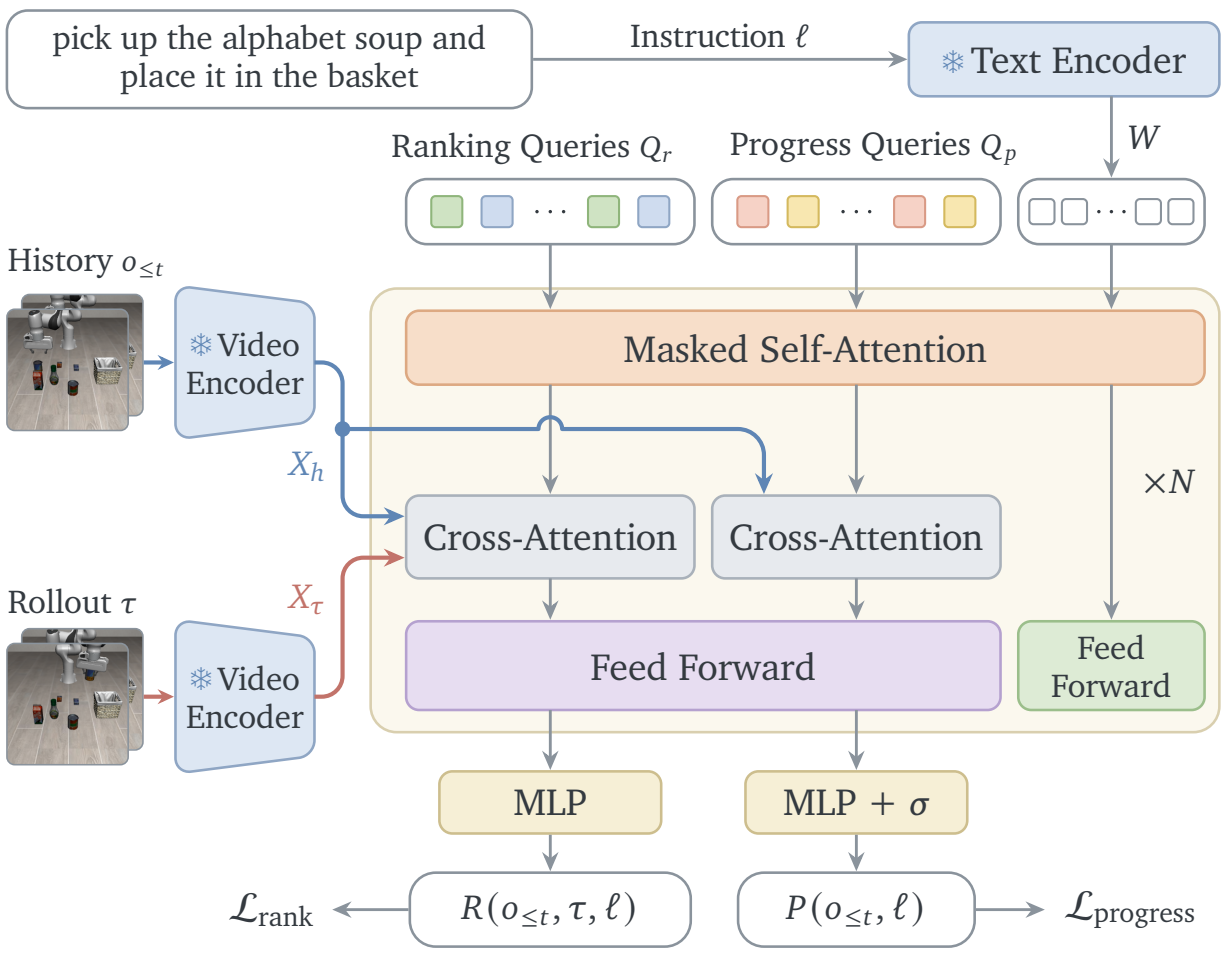

The Q-Former variant builds on a pretrained video representation and uses a lightweight Q-Former-style network~\cite{li2023blip2} to jointly predict the global progress and the local ranking score (\cref{fig:arch}).

\paragraph{Inputs.}
We encode the observation history $o_{\le t}$, a candidate rollout $\tau$, and the instruction $\ell$ into history tokens $X_h$, rollout tokens $X_\tau$, and word tokens $W$,
\begin{equation}
  X_h = \mathcal{E}_v(o_{\le t}), \quad X_\tau = \mathcal{E}_v(\tau), \quad W = \mathcal{E}_\ell(\ell),
  \label{eq:inputs}
\end{equation}
where $\mathcal{E}_v$ is a frozen V-JEPA~2.1 ViT-B video encoder~\cite{murlabadia2026vjepa21} and $\mathcal{E}_\ell$ is a frozen MiniLM text encoder~\cite{minilm, sentencebert}, for which we use the \texttt{all-MiniLM-L12-v2} checkpoint.
Learned embeddings encode the spatial position, the segment, and the temporal order of each visual token.

\paragraph{Q-Former.}
We introduce two sets of learnable queries, $Q_p$ for progress and $Q_r$ for ranking, and control their information flow via attention masks.
At layer $m$, the two sets are updated as
\begin{equation}
  \begin{aligned}
    Q_p^{m+1} &= \mathrm{CA}\big(\mathrm{SA}(Q_p^{m},\, W),\, X_h\big), \\
    Q_r^{m+1} &= \mathrm{CA}\big(\mathrm{SA}(Q_r^{m},\, W,\, Q_p^{m}),\, [X_h, X_\tau]\big),
  \end{aligned}
  \label{eq:query_masks}
\end{equation}
where $\mathrm{SA}(Q, \cdot)$ denotes self-attention over $Q$ and the listed tokens, $\mathrm{CA}(Q, \cdot)$ denotes cross-attention from $Q$ to the listed tokens, and $[\cdot, \cdot]$ denotes concatenation.
Each layer ends with a feed-forward network that is shared by the two sets of queries.
$Q_p$ sees the instruction and the history, so the global progress does not depend on any candidate.
$Q_r$ additionally sees the rollout of a candidate and reads $Q_p$ one way, so the ranking score evaluates each candidate in the context of the global progress.

\paragraph{Outputs.}
After the final layer, we concatenate the queries of each set and predict the global progress and the local ranking score,
\begin{equation}
  \begin{aligned}
    P(o_{\le t}, \ell) &= \sigma\big(\mathrm{MLP}_p(Q_p)\big) \in [0, 1], \\
    R(o_{\le t}, \tau, \ell) &= \mathrm{MLP}_r(Q_r),
  \end{aligned}
  \label{eq:outputs}
\end{equation}
where $\mathrm{MLP}_p$ and $\mathrm{MLP}_r$ are two separate MLP heads and $\sigma$ is the sigmoid function.
The score $R$ is unbounded and is compared among the candidates of one group.

\subsection{VLM variant}

The VLM variant starts from the pretrained Qwen3-VL-4B-Instruct~\cite{bai2025qwen3vl}.
We insert two learnable query tokens into its input sequence: a progress token $\langle\text{prog}\rangle$ after each history frame and a single ranking token $\langle\text{rank}\rangle$ after the rollout frames,
\begin{equation}
  \begin{aligned}
    \mathrm{Tok}(o_{\le t}, \tau, \ell) \rightarrow {} & \mathrm{Tok}(\ell)\, \big[\mathrm{Tok}(o_{t_i})\, \langle\text{prog}\rangle\big]_{i=1}^{N_h} \\
    & \big[\mathrm{Tok}(\tau_j)\big]_{j=1}^{N_r}\, \langle\text{rank}\rangle,
  \end{aligned}
  \label{eq:vlm_sequence}
\end{equation}
where $\mathrm{Tok}(\cdot)$ denotes tokenization, $o_{t_1}, \dots, o_{t_{N_h}}$ are history frames to the current step $t$, and $\tau_1, \dots, \tau_{N_r}$ are frames of the rollout $\tau$, evenly spaced over the lookahead horizon.
\Cref{tab:hparams} lists the numbers of frames $N_h$ and $N_r$.
Every frame is resized to $256 \times 256$ pixels and yields 64 visual tokens.
The causal attention mask of the language model takes the role of the attention masks of the Q-Former variant: the $i$-th progress token attends only to the instruction and the history frames up to $o_{t_i}$, whereas the ranking token attends to the entire sequence, including the rollout.
The outputs follow \cref{eq:outputs}, with the final hidden states of the progress and ranking tokens in place of $Q_p$ and $Q_r$.
Every progress token is supervised during training, and at test time $P$ is read from the last one.
We apply LoRA~\cite{hu2022lora} with rank 32 to the linear layers of the language model.
The adapters, the embeddings of the progress and ranking query tokens, and the two heads are trained, 72.6M parameters in total, and the vision encoder stays frozen.
Training uses the same demonstrations, counterfactual rollouts, and losses as the Q-Former variant.

\subsection{Implementation details}
\label{sec:supp_train}

\Cref{tab:hparams} lists the architecture and training settings of the two variants.
Each training step minimizes the sum of the two losses. For both variants, we keep the checkpoint with the highest local pairwise accuracy on validation rollouts.
We will release the code for reproducibility.

\begin{table}[t]
  \caption{\textbf{Architecture and training settings of the two variants of RoboPRM.}}
  \label{tab:hparams}
  \centering
  \footnotesize
  \setlength{\tabcolsep}{4pt}
  \renewcommand{\arraystretch}{1.0}
  \begin{tabular}{@{}l c c@{}}
    \toprule
    & \textbf{Q-Former} & \textbf{VLM} \\
    \midrule
    Total parameters (incl.\ frozen) & 136.1M & 4.51B \\
    Trainable parameters & 15.9M & 72.6M \\
    Trained modules & Q-Former & LoRA adapters \\
    History / rollout frames & 4 / 8 & 4 / 8 \\
    Encoder input resolution & $384 \times 384$ & $256 \times 256$ \\
    \midrule
    Layers / attention heads & 2 / 8 & -- \\
    Hidden / feed-forward dimension & 512 / 2{,}048 & -- \\
    Progress / ranking queries & 8 / 8 & -- \\
    Dropout & 0.1 & -- \\
    LoRA rank / $\alpha$ / dropout & -- & 32 / 64 / 0.05 \\
    Hidden units of each head & 512 & 1{,}280 \\
    \midrule
    Optimizer & AdamW & AdamW \\
    Learning rate & $3 \times 10^{-4}$ & $1 \times 10^{-4}$ \\
    Learning rate of the heads & $3 \times 10^{-4}$ & $5 \times 10^{-4}$ \\
    Weight decay & 0.05 & 0.01 \\
    Warm-up steps & 300 & 100 \\
    Learning-rate schedule & cosine & cosine \\
    Gradient-norm clipping & 1.0 & 1.0 \\
    Training steps & 12{,}000 & 2{,}000 \\
    Batch size & 64 &  32 \\
    \bottomrule
  \end{tabular}
\end{table}

\section{Counterfactual rollouts}
\label{sec:supp_data}

\paragraph{Perturbations.}
The counterfactual rollouts of both benchmarks span $H = 50$ steps.
\Cref{tab:perturbations} summarizes the perturbation types along the three axes of \cref{sec:method_data} and the quantity that sets the magnitude of each.
On LIBERO the perturbations modify the recorded actions, so their magnitudes are distances and steps; on RoboTwin~2.0 they modify the motions planned by the scripted expert, so several magnitudes are fractions of the planned path.
The position offsets range from 0.5 to 12\,cm on LIBERO and from 1 to 7\,cm on RoboTwin~2.0.
For the position offsets on LIBERO, we additionally sample magnitudes between two adjacent levels whose outcomes differ, so that the closest successful and failed rollouts differ by a median of 4.5\,mm.
\Cref{fig:rollouts_libero,fig:rollouts_robotwin} show the rollouts of one branch step on each benchmark.

\begin{table*}[t]
  \caption{\textbf{Perturbation types.} The last column gives the quantity that sets the magnitude of a perturbation. The expert rollout $\tau^0$ corresponds to zero magnitude.}
  \label{tab:perturbations}
  \centering
  \small
  \setlength{\tabcolsep}{10pt}
  \renewcommand{\arraystretch}{1.1}
  \begin{adjustbox}{max width=\linewidth}
  \begin{tabular}{@{}l l l@{}}
    \toprule
    \textbf{Perturbation} & \textbf{Effect on the rollout} & \textbf{Magnitude} \\
    \midrule
    \multicolumn{3}{@{}l}{\textit{Where the end effector moves}} \\
    \quad Grasp offset & The grasp position is shifted away from that of the expert rollout. & offset distance \\
    \quad Placement offset & The placement or insertion position is shifted. & offset distance \\
    \quad Detour & The end effector first moves toward another object or position. & extent of the detour \\
    \quad Action noise & Random noise is added to the actions. & standard deviation \\
    \midrule
    \multicolumn{3}{@{}l}{\textit{When the gripper actuates}} \\
    \quad Gripper timing & The gripper closes earlier or later than in the expert rollout. & time shift \\
    \quad Repeated closing & The gripper closes and opens again before the grasp. & number of cycles \\
    \quad Early release & The gripper opens before the object reaches its target position. & distance to the target \\
    \midrule
    \multicolumn{3}{@{}l}{\textit{How far the motion advances}} \\
    \quad Early stop & The placing motion ends before the object reaches its target position. & remaining distance \\
    \quad Incomplete articulation & An articulated object is moved only part of the way. & completed fraction \\
    \quad Pause & The robot holds still before it continues. & duration \\
    \bottomrule
  \end{tabular}
  \end{adjustbox}
\end{table*}

\paragraph{Continuation and labels.}
After the $H$ steps of a rollout, the execution continues so that the outcome of the rollout can be measured (\cref{sec:method_data}).
On LIBERO, whose demonstrations are teleoperated, we replay the remaining recorded actions of the demonstration.
The replay stops when one of three events occurs: the goal predicate of the subgoal has held for 10 consecutive steps, the recorded actions are exhausted, or the execution has run 40 steps longer than the execution of the expert rollout $\tau^0$.
On RoboTwin~2.0, whose demonstrations come from scripted experts, the expert script resumes from the current state, replans all subsequent motions, and runs to its end.
RoboTwin~2.0 defines a success check only for the whole task, and we use this check to determine the outcome.
The label $y^i$ is the value of the goal predicate (LIBERO) or of the task success check (RoboTwin~2.0) at the end of the execution.
The step $t^i$ is the first step at which this predicate or check holds.
We set the margin $\Delta$ to 10 steps.
A group is used only if its expert rollout $\tau^0$ succeeds.

\paragraph{Statistics.}
On LIBERO, 61\% of the perturbed rollouts still succeed ($y^i = 1$).
Take the rollouts of a group that share a perturbation type and differ only in magnitude.
Over all such subsets, the rollout with the smallest magnitude succeeds in 92\% and the rollout with the largest magnitude in 38\%.
On RoboTwin~2.0, the three corresponding numbers are 57\%, 89\%, and 40\%.
On LIBERO, 74\% of the preference pairs in \cref{eq:pref_pairs} come from the outcome term and 26\% from the completion-time term.
The expert rollout $\tau^0$ appears in 12\% of these pairs.
On RoboTwin~2.0, the three numbers are 65\%, 35\%, and 15\%.

\section{Experimental details}
\label{sec:supp_exp}

\subsection{Evaluation of progress models}
\label{sec:supp_eval}

\begin{table}[t]
  \caption{\textbf{Global progress and local ranking of progress models on in-domain data.}
  Bold: best overall. Underline: best among zero-shot models.}
  \label{tab:pm_eval}
  \centering
  \small
  \setlength{\tabcolsep}{8pt}
  \renewcommand{\arraystretch}{1.15}
  \begin{tabular}{@{}l c c@{}}
    \toprule
    \multirow{2}{*}[-2pt]{\textbf{Progress model}} & \textbf{Global} & \textbf{Local} \\
    & VOC & Pairwise accuracy \\
    \midrule
    \multicolumn{3}{@{}l}{\textit{Zero-shot}} \\
    TOPReward     & 0.910 & \underline{0.663} \\
    VLAC          & 0.751 & 0.609 \\
    RoboReward    & \underline{0.936} & 0.601 \\
    GVL           & 0.555 & 0.552 \\
    \midrule
    \multicolumn{3}{@{}l}{\textit{LIBERO in training data}} \\
    Robometer     & 0.930 & 0.750 \\
    Robo-Dopamine & 0.929 & 0.736 \\
    Robot Critics & \textbf{0.988} & 0.712 \\
    ReWiND        & 0.628 & 0.559 \\
    \textbf{RoboPRM (ours)} & 0.966 & \textbf{0.907} \\
    \bottomrule
  \end{tabular}
\end{table}

\paragraph{Models.}
GVL~\cite{gvl} prompts a VLM to predict the task completion of each frame from shuffled frames, and TOPReward~\cite{topreward} uses the token probability that a VLM assigns to task completion as the progress estimate.
We use Qwen3-VL-8B-Instruct for both.
VLAC~\cite{vlac} is a pairwise progress critic trained on egocentric human videos and public robot data.
RoboReward~\cite{lee2026roboreward} fine-tunes a VLM on real-robot videos from Open X-Embodiment~\cite{o2024open} and RoboArena to predict an end-of-episode progress score.
Robometer~\cite{liang2026robometer} jointly learns progress and trajectory preferences from demonstrations and failed trajectories.
For ReWiND~\cite{zhang2025rewind}, we use a checkpoint that the Robometer authors retrained on the Robometer training set.
Robo-Dopamine~\cite{robodopamine} is a general process reward model.
Robot Critics~\cite{robotcritics} trains a VLM to compare two frames of a task, for a specific policy and task set.
As no critic for LIBERO is available, we train one with the authors' code and backbone on $\pi_0$ episodes of the ten LIBERO-Long tasks.
We score all models following their official or reference implementations.

\paragraph{Metrics and test data.}
VOC is the Spearman correlation between the per-frame progress that a model predicts and the normalized time, computed on 16 frames sampled uniformly from each successful episode and averaged over episodes.
We compute it on episodes of $\pi_{0.5}$ rather than on the official demonstrations, so that no model has seen the evaluation episodes during training.
For RoboPRM, VOC uses the global progress $P$.
The counterfactual rollouts for pairwise accuracy are constructed from held-out demonstrations, which belong to the training tasks but are never used for the training or model selection of RoboPRM.
The test set contains 139 groups, with 5,896 outcome pairs and 2,135 completion-time pairs from \cref{eq:pref_pairs}.
A pair counts as correct when the preferred rollout receives the higher score, and ties count as half.
Robot Critics outputs a preference between two frames instead of per-frame progress.
For VOC, we score each frame by the number of comparisons it wins against the other frames of the episode, and for pairwise accuracy, we compare the last frames of the two rollouts.
\Cref{tab:pm_eval} lists the exact values of both metrics for all models.
They are plotted in \cref{fig:pm_eval} and discussed in \cref{sec:exp_estimators} of the main paper.

\begin{table}[t]
  \caption{\textbf{Closed-loop success rate on LIBERO over three policy seeds} (\%, mean $\pm$ standard deviation).}
  \label{tab:libero_std}
  \centering
  \small
  \setlength{\tabcolsep}{8pt}
  \renewcommand{\arraystretch}{1.1}
  \begin{tabular}{@{}l c c@{}}
    \toprule
    \textbf{Method} & \textbf{LIBERO-Long} & \textbf{LIBERO-Plus Long} \\
    \midrule
    \rowcolor{baselinebg} $\pi_0$ & $86.4 \pm 0.7$ & $66.0 \pm 1.0$ \\
    \rowcolor{oursbg} \textit{+ Ours} & $92.8 \pm 1.2$ & $73.2 \pm 0.3$ \\
    \midrule
    \rowcolor{baselinebg} $\pi_{0.5}$ & $94.9 \pm 0.4 $ & $81.3 \pm 0.5$ \\
    \rowcolor{oursbg} \textit{+ Ours} & $96.3 \pm 0.5$ & $83.2 \pm 0.3$ \\
    \bottomrule
  \end{tabular}
\end{table}

\subsection{Steering settings}
\label{sec:supp_steer}

\Cref{tab:steer_settings} lists the lookahead horizon $H$ and the number of executed actions $E$ for each policy.
The lookahead horizon equals the number of actions that the policy predicts per inference.
On RoboTwin~2.0, all three policies execute the full predicted sequence, as in their released evaluation code.
For each policy, the baseline and all steering methods execute the same number of actions per inference.
Motus predicts one action for every three frames of the demonstrations, so its 16 actions cover 48 frames, a duration comparable to the 50 actions of $\pi_{0.5}$.

A run covers 500 episodes on LIBERO-Long, one episode for each of the 2,519 variants of LIBERO-Plus Long, and 20 episodes per task on RoboTwin~2.0.
Motus is run for 100 episodes on each of its five tasks.
\Cref{tab:libero_std} reports the mean and the standard deviation of the success rate on LIBERO over the three policy seeds for the unsteered policies and RoboPRM.
The standard deviation stays within 1.2 points, well below the gains of RoboPRM for $\pi_0$.

\begin{table}[t]
  \caption{\textbf{Steering settings for each policy.} $H$ is the lookahead horizon and $E$ is the number of actions executed before replanning.}
  \label{tab:steer_settings}
  \centering
  \small
  \setlength{\tabcolsep}{8pt}
  \renewcommand{\arraystretch}{1.1}
  \begin{tabular}{@{}l l c c@{}}
    \toprule
    \textbf{Policy} & \textbf{Benchmark} & $H$ & $E$ \\
    \midrule
    $\pi_0$ & LIBERO & 50 & 10 \\
    $\pi_{0.5}$ & LIBERO & 50 & 10 \\
    \midrule
    $\pi_{0.5}$ & RoboTwin~2.0 & 50 & 50 \\
    X-VLA & RoboTwin~2.0 & 30 & 30 \\
    Motus & RoboTwin~2.0 & 16 & 16 \\
    \bottomrule
  \end{tabular}
\end{table}

\section{Additional analysis}
\label{sec:supp_analysis}

\subsection{Selection headroom}
\label{sec:supp_headroom}

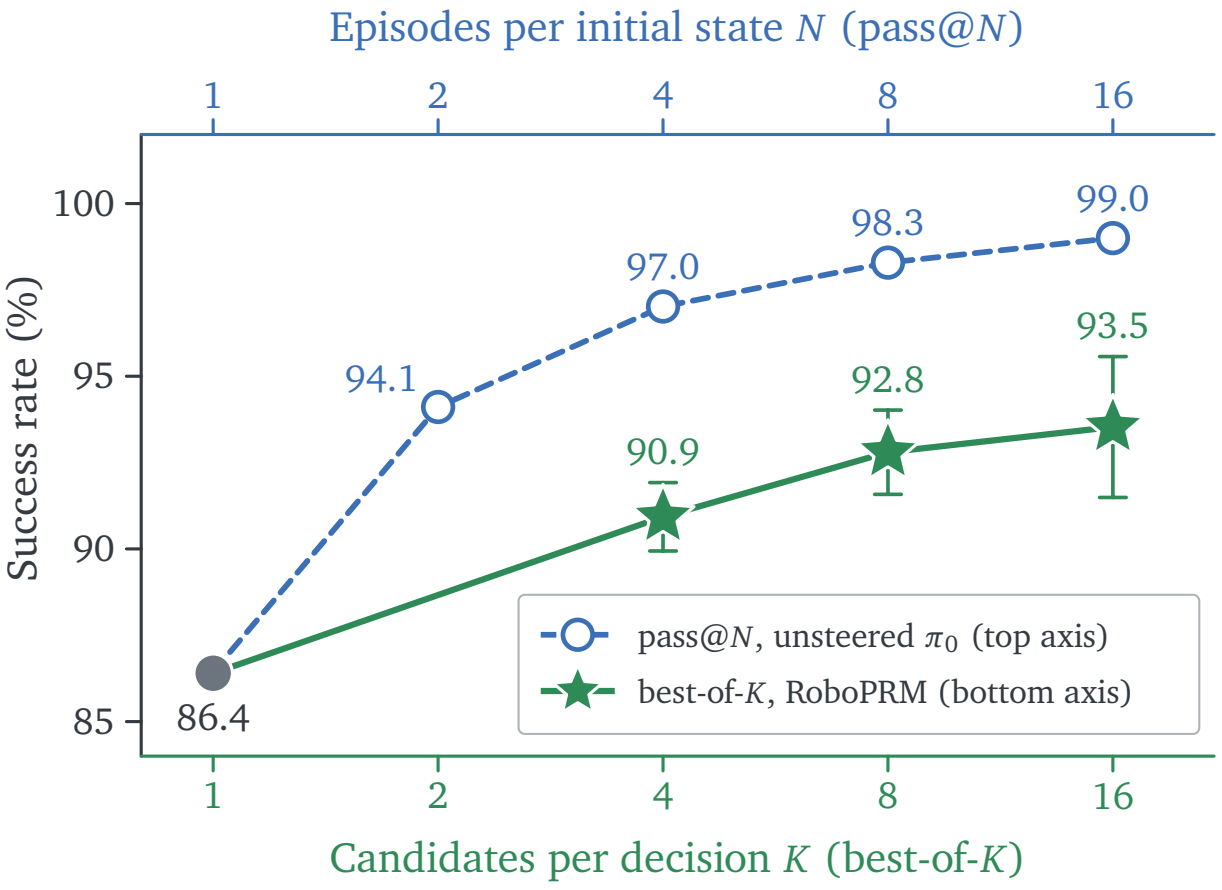
\begin{figure}[t]
  \centering
  \definecolor{dcink}{HTML}{343A40}
  \definecolor{dcmuted}{HTML}{6C757D}
  \definecolor{hrpass}{HTML}{3B6FB6}
  \def\figw{8.2} \def\skh{4.2} \def\gl{0.95}
  \pgfmathsetmacro{\skw}{\figw-\gl}
  \begin{tikzpicture}[font=\footnotesize, text=dcink,
      base/.style={circle, draw=white, fill=dcmuted, line width=0.6pt, inner sep=0pt, minimum size=2.6mm},
      ring/.style={circle, draw=hrpass, fill=white, line width=0.9pt, inner sep=0pt, minimum size=2.0mm},
      star/.pic={\path[draw=white, fill=gaingreen, line width=0.6pt, line join=round]
        (90:2.2mm) -- (126:0.99mm) -- (162:2.2mm) -- (198:0.99mm) -- (234:2.2mm) -- (270:0.99mm) -- (306:2.2mm)
        -- (342:0.99mm) -- (18:2.2mm) -- (54:0.99mm) -- cycle;},
      axis/.style={draw=dcink, line width=0.6pt, line cap=round},
      lab/.style={inner sep=1pt, fill=white}]
    \begin{scope}[x=\skw cm/4.77, y=\skh cm/18, shift={(0.32, -84)}]
      \draw[axis] (-0.32, 102) -- (-0.32, 84);
      \draw[axis, draw=gaingreen] (-0.32, 84) -- (4.45, 84);
      \draw[axis, draw=hrpass] (-0.32, 102) -- (4.45, 102);
      \foreach \x/\k in {0/1, 1/2, 2/4, 3/8, 4/16} {
        \draw[axis, draw=gaingreen] (\x, 84) -- ++(0, -1mm);
        \node[anchor=north, inner sep=0pt, text=gaingreen] at ([yshift=-1.7mm]\x, 84) {\k};
        \draw[axis, draw=hrpass] (\x, 102) -- ++(0, 1mm);
        \node[anchor=south, inner sep=0pt, text=hrpass] at ([yshift=1.7mm]\x, 102) {\k};
      }
      \foreach \t in {85, 90, 95, 100} {
        \draw[axis] (-0.32, \t) -- ++(-1mm, 0);
        \node[anchor=east, inner sep=0pt] at ([xshift=-1.7mm]-0.32, \t) {\t};
      }
      \node[font=\small, anchor=north, inner sep=0pt, text=gaingreen] at ([yshift=-5.6mm]2.065, 84)
        {Candidates per decision $K$ (best-of-$K$)};
      \node[font=\small, anchor=south, inner sep=0pt, text=hrpass] at ([yshift=5.6mm]2.065, 102)
        {Episodes per initial state $N$ (pass@$N$)};
      \node[font=\small, anchor=south, inner sep=0pt, rotate=90] at ([xshift=-6.6mm]-0.32, 93.5) {Success rate (\%)};
      \draw[draw=hrpass, line width=1.1pt, line join=round, line cap=round, dash pattern=on 3pt off 2pt]
        (0, 86.44) -- (1, 94.11) -- (2, 97.02) -- (3, 98.29) -- (4, 99.00);
      \draw[draw=gaingreen, line width=1.2pt, line join=round, line cap=round]
        (0, 86.4) -- (2, 90.93) -- (3, 92.80) -- (4, 93.53);
      \foreach \x/\m/\s in {2/90.93/0.99, 3/92.80/1.22, 4/93.53/2.04} {
        \draw[draw=gaingreen, line width=0.7pt, line cap=round] (\x, \m-\s) -- (\x, \m+\s)
          ([xshift=-0.9mm]\x, \m-\s) -- ([xshift=0.9mm]\x, \m-\s) ([xshift=-0.9mm]\x, \m+\s) -- ([xshift=0.9mm]\x, \m+\s);
      }
      \node[lab, anchor=north] at ([yshift=-1.6mm]0, 86.4) {86.4};
      \node[lab, anchor=south, text=gaingreen] at ([yshift=0.7mm]2, 91.92) {90.9};
      \node[lab, anchor=south, text=gaingreen] at ([yshift=0.7mm]3, 94.02) {92.8};
      \node[lab, anchor=south, text=gaingreen] at ([yshift=0.7mm]4, 95.57) {93.5};
      \node[lab, anchor=south east, text=hrpass] at ([xshift=-0.9mm, yshift=0.5mm]1, 94.11) {94.1};
      \node[lab, anchor=south, text=hrpass] at ([yshift=1.3mm]2, 97.02) {97.0};
      \node[lab, anchor=south, text=hrpass] at ([yshift=1.3mm]3, 98.29) {98.3};
      \node[lab, anchor=south, text=hrpass] at ([yshift=1.3mm]4, 99.00) {99.0};
      \foreach \x/\m in {1/94.11, 2/97.02, 3/98.29, 4/99.00} {\node[ring] at (\x, \m) {};}
      \foreach \x/\m in {2/90.93, 3/92.80, 4/93.53} {\pic at (\x, \m) {star};}
      \node[base] at (0, 86.4) {};
      \coordinate (lg) at ([xshift=-47.0mm, yshift=10.9mm]4.45, 84); %
      \draw[draw=dcmuted!55, fill=white, line width=0.4pt, rounded corners=1.2pt]
        (lg) rectangle ([xshift=46.0mm, yshift=-9.4mm]lg);
      \draw[draw=hrpass, line width=1.1pt, dash pattern=on 3pt off 2pt]
        ([xshift=1.5mm, yshift=-2.7mm]lg) -- ([xshift=6.5mm, yshift=-2.7mm]lg);
      \node[ring] at ([xshift=4.0mm, yshift=-2.7mm]lg) {};
      \draw[draw=gaingreen, line width=1.2pt] ([xshift=1.5mm, yshift=-6.5mm]lg) -- ([xshift=6.5mm, yshift=-6.5mm]lg);
      \pic[scale=0.8] at ([xshift=4.0mm, yshift=-6.5mm]lg) {star};
      \node[font=\scriptsize, inner sep=0pt, anchor=base west] at ([xshift=8.0mm, yshift=-3.5mm]lg)
        {pass@$N$, unsteered $\pi_0$ (top axis)};
      \node[font=\scriptsize, inner sep=0pt, anchor=base west] at ([xshift=8.0mm, yshift=-7.3mm]lg)
        {best-of-$K$, RoboPRM (bottom axis)};
    \end{scope}
    \path (-\gl, 0) -- (\figw-\gl, 0);
  \end{tikzpicture}
  \caption{\textbf{Selection headroom of $\pi_0$ on LIBERO-Long.}
  The two curves share only the vertical axis: $K$ counts candidates per decision and $N$ counts whole episodes, so they are not to be compared at the same horizontal position.
  Green (bottom axis): best-of-$K$ steering with RoboPRM, which selects among $K$ candidates at every decision; error bars show the standard deviation over three seeds.
  Blue (top axis): pass@$N$ of the unsteered policy, the probability that at least one of $N$ whole episodes from the same initial state succeeds.
  The gray dot marks the unsteered policy ($K = N = 1$).}
  \label{fig:headroom}
\end{figure}

The upper bound of best-of-$K$ steering is set by an ideal scorer that selects, at every decision, the candidate that leads to success.
Whether a candidate does so depends on all later decisions.
This bound is therefore hard to obtain directly.
As a proxy, we use a quantity that is easy to measure: pass@$N$, the probability that at least one of $N$ independent episodes from the same initial state succeeds.
We estimate it by running the unsteered policy from 200 fixed initial states with 16 seeds each.
It measures how often the samples of a policy contain a success.
Best-of-$K$ steering and pass@$N$ differ in meaning: the former selects among $K$ candidates at every decision, whereas the latter corresponds to an oracle that selects among $N$ whole episodes.
Therefore, pass@$N$ is only an estimate of how much room a policy leaves on a task instead of a strict upper bound.

\Cref{fig:headroom} shows both quantities for $\pi_0$ on LIBERO-Long.
For this policy, pass@$N$ rises from 86.4\% at $N = 1$ to 99.0\% at $N = 16$.
With RoboPRM, the success rate of best-of-$K$ steering rises from 86.4\% without steering to 93.5\% at $K = 16$, which leaves part of this room unused. The estimate also implies why the gain differs across policies.
On LIBERO-Long, $\pi_{0.5}$ already succeeds in 94.9\% of single episodes, and its pass@$N$ reaches 99.5\% at $N = 16$.
This leaves little room for selection, consistent with its smaller gain from steering.

\subsection{Inference cost}
\label{sec:supp_cost}

\begin{figure*}[t]
  \centering
  \definecolor{dcink}{HTML}{343A40}
  \definecolor{dcmuted}{HTML}{6C757D}
  \definecolor{dcfail}{HTML}{B5615A}
  \begin{tikzpicture}[x=1cm, y=1cm, font=\footnotesize, text=dcink,
      hdr/.style={anchor=south, inner sep=0pt},
      rowlab/.style={anchor=east, inner sep=0pt, align=right, text width=2.2cm},
      note/.style={fill=white, inner sep=1.2pt, font=\scriptsize},
      ok/.pic={\fill[white] (0,0) circle (0.195); \fill[gaingreen] (0,0) circle (0.16);
        \draw[white, line width=0.95pt, line cap=round, line join=round] (-0.077,0.0) -- (-0.021,-0.063) -- (0.085,0.07);},
      bad/.pic={\fill[white] (0,0) circle (0.195); \fill[dcfail] (0,0) circle (0.16);
        \draw[white, line width=0.95pt, line cap=round] (-0.063,-0.063) -- (0.063,0.063) (-0.063,0.063) -- (0.063,-0.063);}]
    \def\lw{2.35}  \def\fw{2.92}  \def\fh{1.78}  \def\dx{0.05}  \def\dg{0.24}  \def\rg{0.07}  \def\pg{0}
    \def\frm#1#2#3{%
      \begin{scope}
        \clip[rounded corners=1.5pt] (#1, #2) rectangle ++(\fw, -\fh);
        \node[inner sep=0pt, anchor=center] at (#1+0.5*\fw, #2-0.5*\fh)
          {\includegraphics[width=\fw cm]{figs/X_suppl/rollouts/#3}};
      \end{scope}
      \draw[dcmuted!60, line width=0.3pt, rounded corners=1.5pt] (#1, #2) rectangle ++(\fw, -\fh);}
    \pgfmathsetmacro{\xe}{\lw+4*(\fw+\dx)-\dx+\dg} %
    \foreach \j/\lab in {0/6, 1/12, 2/18, 3/24} {
      \node[hdr] at (\lw+\j*\fw+\j*\dx+0.5*\fw, 0.12) {$t{+}\lab$};
    }
    \node[hdr] at (\xe+0.5*\fw, 0.12) {End of the execution};
    \draw[dcmuted, line width=0.4pt, line join=round] (\lw+0.02, 0.56) -- ++(0, 0.09) -- (\lw+4*\fw+3*\dx-0.02, 0.65) -- ++(0, -0.09);
    \node[hdr, fill=white, inner xsep=3pt] at (\lw+2*\fw+1.5*\dx, 0.57) {Rollout over the lookahead horizon};
    \foreach \i/\name/\lab/\mark in {0/expert/{Expert rollout $\tau^0$}/ok, 1/mild/{Placement offset\\4\,cm}/ok, 2/strong/{Placement offset\\9\,cm}/bad, 3/release/{Early release}/bad} {
      \pgfmathsetmacro{\yr}{-\i*(\fh+\rg)-floor(\i/2)*\pg}
      \node[rowlab] at (\lw-0.14, \yr-0.5*\fh) {\lab};
      \foreach \j in {0, 1, 2, 3} {\frm{\lw+\j*\fw+\j*\dx}{\yr}{libero_\name_\j.jpg}}
      \frm{\xe}{\yr}{libero_\name_end.jpg}
      \pic[scale=0.9] at (\xe+\fw-0.24, \yr-0.24) {\mark};
    }

  \end{tikzpicture}
  \caption{\textbf{Counterfactual rollouts on LIBERO.}
  Four rollouts that branch from the same observation $o_t$, before the moka pot is placed on the stove.
  The check and the cross give the label $y^i$ at the end of the continued execution.
  With the early release, the moka pot comes to rest at the edge of the stove.}
  \label{fig:rollouts_libero}
\end{figure*}
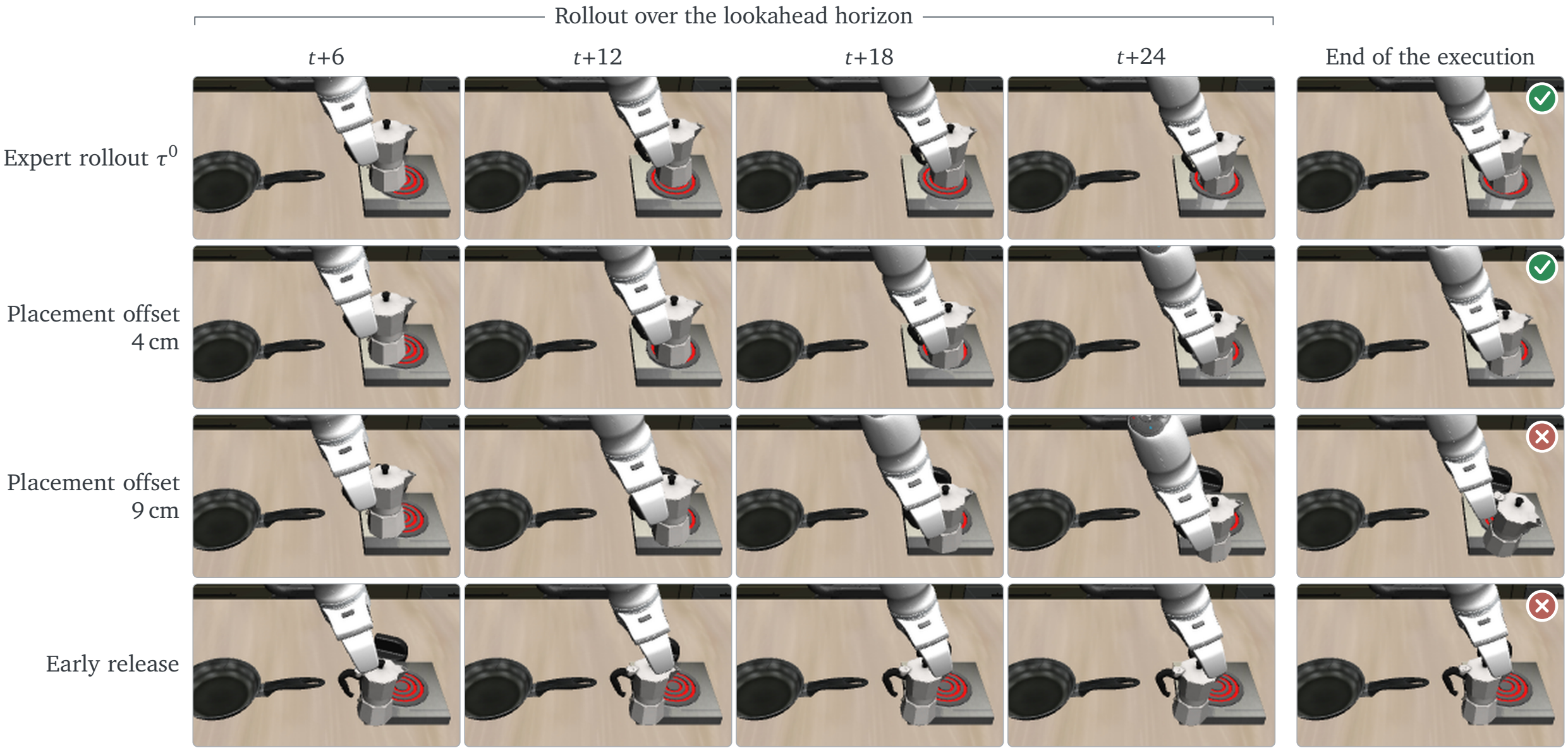

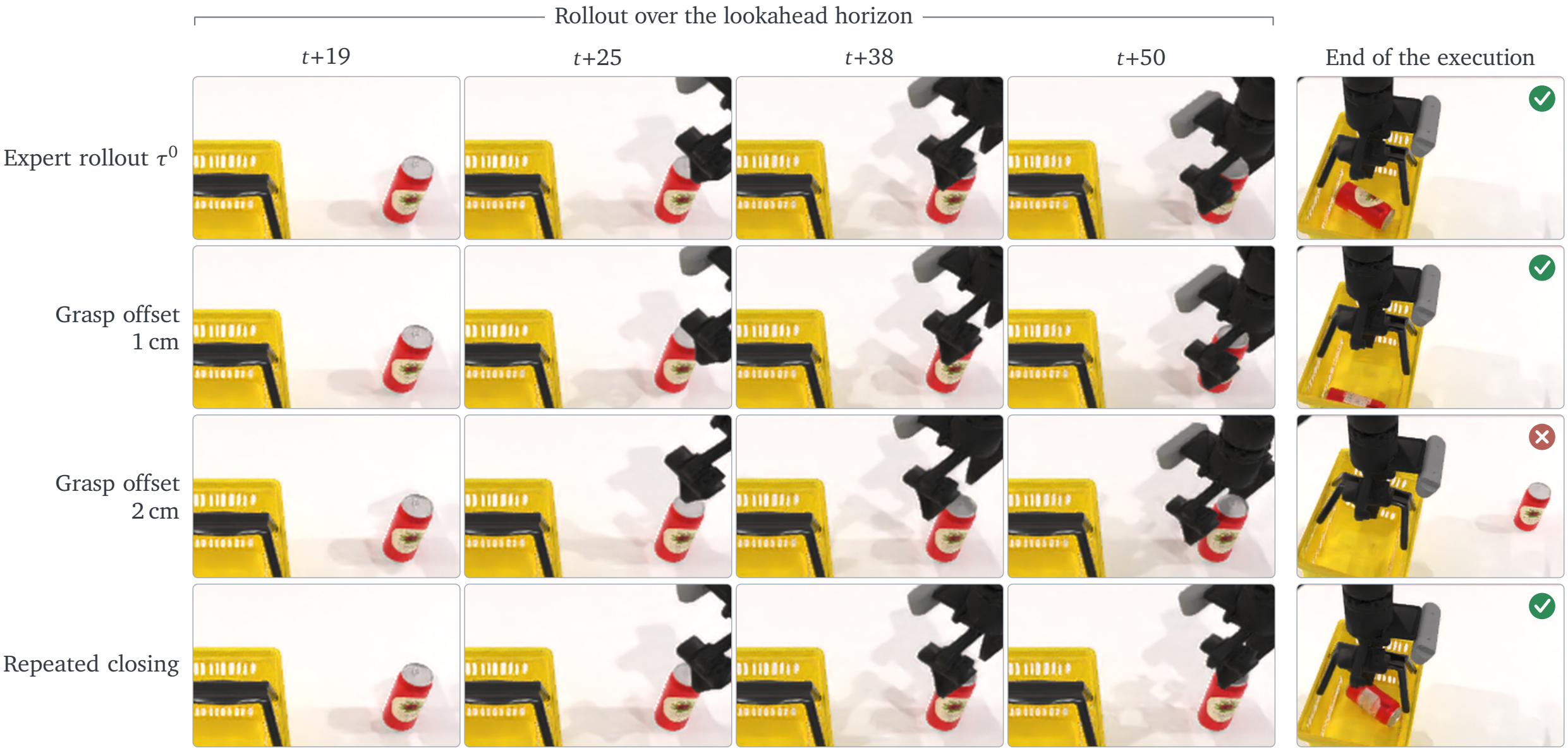
\begin{figure*}[t]
  \centering
  \definecolor{dcink}{HTML}{343A40}
  \definecolor{dcmuted}{HTML}{6C757D}
  \definecolor{dcfail}{HTML}{B5615A}
  \begin{tikzpicture}[x=1cm, y=1cm, font=\footnotesize, text=dcink,
      hdr/.style={anchor=south, inner sep=0pt},
      rowlab/.style={anchor=east, inner sep=0pt, align=right, text width=2.2cm},
      note/.style={fill=white, inner sep=1.2pt, font=\scriptsize},
      ok/.pic={\fill[white] (0,0) circle (0.195); \fill[gaingreen] (0,0) circle (0.16);
        \draw[white, line width=0.95pt, line cap=round, line join=round] (-0.077,0.0) -- (-0.021,-0.063) -- (0.085,0.07);},
      bad/.pic={\fill[white] (0,0) circle (0.195); \fill[dcfail] (0,0) circle (0.16);
        \draw[white, line width=0.95pt, line cap=round] (-0.063,-0.063) -- (0.063,0.063) (-0.063,0.063) -- (0.063,-0.063);}]
    \def\lw{2.35}  \def\fw{2.92}  \def\fh{1.78}  \def\dx{0.05}  \def\dg{0.24}  \def\rg{0.07}  \def\pg{0}
    \def\frm#1#2#3{%
      \begin{scope}
        \clip[rounded corners=1.5pt] (#1, #2) rectangle ++(\fw, -\fh);
        \node[inner sep=0pt, anchor=center] at (#1+0.5*\fw, #2-0.5*\fh)
          {\includegraphics[width=\fw cm]{figs/X_suppl/rollouts/#3}};
      \end{scope}
      \draw[dcmuted!60, line width=0.3pt, rounded corners=1.5pt] (#1, #2) rectangle ++(\fw, -\fh);}
    \pgfmathsetmacro{\xe}{\lw+4*(\fw+\dx)-\dx+\dg} %
    \foreach \j/\lab in {0/19, 1/25, 2/38, 3/50} {
      \node[hdr] at (\lw+\j*\fw+\j*\dx+0.5*\fw, 0.12) {$t{+}\lab$};
    }
    \node[hdr] at (\xe+0.5*\fw, 0.12) {End of the execution};
    \draw[dcmuted, line width=0.4pt, line join=round] (\lw+0.02, 0.56) -- ++(0, 0.09) -- (\lw+4*\fw+3*\dx-0.02, 0.65) -- ++(0, -0.09);
    \node[hdr, fill=white, inner xsep=3pt] at (\lw+2*\fw+1.5*\dx, 0.57) {Rollout over the lookahead horizon};
    \foreach \i/\name/\lab/\mark in {0/expert/{Expert rollout $\tau^0$}/ok, 1/mild/{Grasp offset\\1\,cm}/ok, 2/strong/{Grasp offset\\2\,cm}/bad, 3/hesitate/{Repeated closing}/ok} {
      \pgfmathsetmacro{\yr}{-\i*(\fh+\rg)-floor(\i/2)*\pg}
      \node[rowlab] at (\lw-0.14, \yr-0.5*\fh) {\lab};
      \foreach \j in {0, 1, 2, 3} {\frm{\lw+\j*\fw+\j*\dx}{\yr}{robotwin_\name_\j.jpg}}
      \frm{\xe}{\yr}{robotwin_\name_end.jpg}
      \pic[scale=0.9] at (\xe+\fw-0.24, \yr-0.24) {\mark};
    }

  \end{tikzpicture}
  \caption{\textbf{Counterfactual rollouts on RoboTwin~2.0.}
  Four rollouts that branch from the same observation $o_t$, before the can is grasped; the task is to place the can in the basket and lift the basket.
  The rollout frames are zoomed on the can and the gripper.
  The check and the cross give the label $y^i$ at the end of the continued execution.
  With repeated closing, the task is completed at step 328 instead of step 242.}
  \label{fig:rollouts_robotwin}
\end{figure*}

\begin{table}[t]
  \caption{\textbf{Scoring time per decision for eight candidates.}}
  \label{tab:latency}
  \centering
  \small
  \setlength{\tabcolsep}{10pt}
  \renewcommand{\arraystretch}{1.1}
  \begin{tabular}{@{}l c@{}}
    \toprule
    \textbf{Scorer} & \textbf{Time (s)} \\
    \midrule
    Robometer & 1.12 \\
    RoboPRM (VLM) & 0.88 \\
    \textbf{RoboPRM (Q-Former)} & \textbf{0.38} \\
    \bottomrule
  \end{tabular}
\end{table}

Test-time steering simulates and scores $K$ candidates at every decision.
We measure the cost of both parts for $\pi_0$ on LIBERO-Long, with $K = 8$ and a lookahead horizon of 50 steps. The scoring time is measured on a single RTX~6000 Ada GPU.
The three scorers are given the same decisions.
Each decision has eight candidates, and each candidate is an eight-frame rollout at $256 \times 256$ pixels.
RoboPRM additionally receives four history frames.
\Cref{tab:latency} reports the median over 40 scoring calls.
The Q-Former variant scores the candidates of a decision in 0.38\,s, about one third of the time of Robometer.
The VLM variant and Robometer share the same backbone and take 0.88\,s and 1.12\,s, respectively.

The simulation time does not depend on the scorer.
Simulating and rendering the eight candidates for 50 steps takes about 5\,s per decision, the largest part of the time a decision takes.
Scoring with the Q-Former variant adds less than one tenth of this time.
Replacing the ground-truth simulator with a more efficient and physically plausible world model is a direction of our future work.

\subsection{Example rollouts}
\label{sec:supp_real}

In \cref{fig:rollouts_libero,fig:rollouts_robotwin}, a small perturbation (a placement offset of 4\,cm, a grasp offset of 1\,cm) leaves the outcome unchanged, a larger one of the same type (9\,cm, 2\,cm) changes it, and repeated closing delays the completion of the task.
On RoboTwin~2.0, the rollouts with the two grasp offsets look alike inside the lookahead horizon, although their outcomes differ.

\end{document}